\documentclass[final,hidelinks,onefignum,onetabnum]{siamart250211}

\usepackage{mathtools}
\usepackage{lipsum}
\usepackage{comment}
\usepackage{amsfonts}
\usepackage{bbm,amssymb}
\usepackage{graphicx}
\usepackage{epstopdf}
\usepackage{algorithmic}
\usepackage{subcaption}
\usepackage{mathrsfs}
\usepackage{enumerate}
\usepackage[export]{adjustbox}
\usepackage{ulem}
\ifpdf
  \DeclareGraphicsExtensions{.eps,.pdf,.png,.jpg}
\else
  \DeclareGraphicsExtensions{.eps}
\fi

\newsiamremark{remark}{Remark}
\newsiamremark{hypothesis}{Hypothesis}
\crefname{hypothesis}{Hypothesis}{Hypotheses}
\newsiamthm{claim}{Claim}
\newsiamremark{fact}{Fact}
\crefname{fact}{Fact}{Facts}

\newcommand*{\QEDB}{\null\nobreak\hfill\ensuremath{\square}}%

\theoremstyle{definition}

\newtheorem{thm}{Theorem}[section]

\newtheorem{example}[thm]{Example}

\usepackage{dcolumn}
\newcolumntype{2}{D{.}{}{2.0}}

\newcommand{\N}{{\mathbb{N}}}
\newcommand{\R}{{\mathbb{R}}}

\newcommand{\Z}{{\mathbb{Z}}}
\newcommand{\C}{{\mathbb{C}}}

\newcommand{\E}{{\mathbb{E}}}

\newcommand{\ba}{\begin{array}}
\newcommand{\ea}{\end{array}}
\newcommand{\grad}{\nabla}

\newcommand{\supp}{\text{supp}}

\definecolor{darkgreen}{rgb}{0.0, 0.5, 0.0}
\newcommand{\Norm}[1]{\left|\!\left|#1\right|\!\right|}

\headers{Stationary Process Scattering}{W. Czaja, B. Kolstoe, and D. Koralov}

\title{Stationary Process Scattering\thanks{Submitted to the editors November 23, 2026.\funding{The second named author was supported by the Intramural Research Program of the National Institute on Aging of the NIH, as well as by the National Science Foundation under Award No. 2602501.}
}}

\author{Wojciech Czaja\thanks{Department of Mathematics, University of Maryland, College Park, MD (\email{czaja@umd.edu})} \and Brandon Kolstoe\thanks{Department of Mathematics, University of California, Los Angeles, CA \\(\email{bkolstoe@math.ucla.edu})} \and David Koralov\thanks{Department of Mathematics, Duke University, Durham, NC (\email{david.koralov@duke.edu)}}}

\usepackage{amsopn}

\begin{document}

\maketitle

% REQUIRED
\begin{abstract}Numerous constructions of scattering transforms, mathematical tools similar to convolutional neural networks, have been applied and studied for a wide range of data. However, in the case where the inputs are strictly stationary processes, scattering transforms which use wavelet-based convolutional filters have mainly been investigated. In this paper, we extend scattering transforms for strictly stationary processes to use more general kinds of filters and prove that these transforms exhibit properties similar to those in the deterministic case. In particular, we consider the case when time-frequency-based filters are used.

\end{abstract}

% REQUIRED

% REQUIRED

\section{Introduction}

Modern signal processing and data analysis tools are highly dependent on our ability to efficiently extract discriminative, informative, meaningful, and salient information from vast amounts of processed data. Neural networks today excel at automated representation learning and feature extraction for such purposes. However, even in the era of deep learning and end-to-end neural networks, analytically derived features and mathematical transformations which map data into the corresponding feature spaces remain vital due to their ability to directly incorporate physical properties, provide certainty via mathematical guarantees, or thrive in small-domain regimes. Most importantly, expert-designed and domain-specific feature extractors offer interpretability and transparency that cannot be matched by non-interpretable models which dominate the field of machine learning applications today. They also allow us to build upon established human expertise rather than raw data patterns and provide scientific insight and actionable understanding.

Scattering transforms are one such example of a recent and extremely valuable tool in data analysis, which combines superior mathematical guarantees with reliable numerical performance. Motivated by classification problems and deep learning, St\'ephane Mallat developed the original scattering transform as a stable feature extractor, by incorporating a cascade of wavelet transforms and the complex modulus \cite{MallatOrig}.
Mallat’s construction resulted in a non-linear and non-expansive operator which maps signals into a feature space where the representation is asymptotically translation-invariant and Lipschitz continuous with respect to $C^1$ diffeomorphisms.

The original scattering transform and the following developments by Bruna and Mallat \cite{Bruna_Thesis,Bruna_Mallat1,Bruna_Mallat2} and their collaborators \cite{Lostanlen_Mallat3,Anden_Mallat3,brochard_thesis, Sifre_Mallat2,waldspurger_thesis,Waldspurger} relied on directional wavelet-based filters, which extract scale, orientation, and location features. Furthermore, demonstrating its versatility, the concept of scattering transforms has been generalized to use other types of filtering operators, including time-frequency-based filters, which extract location and frequency features \cite{CzajaScat1,CzajaScat2}, as well as more general, frame-based filters and nonlinear pointwise operators \cite{WiatowskiBIG,W/G/BDecay}. While the majority of scattering transforms have been designed to work with either functional or deterministic data, such as audio signals and images, scattering transforms have also been developed for other domains. In this context, it is important to mention that the original papers from the very beginning considered extensions and generalizations of scattering transforms for stochastic processes and stochastic data \cite{Bruna_Thesis,Bruna_Mallat2,MallatOrig}. At the same time, further generalizations were proposed for functions and data on graphs \cite{Chen_Mallat1,Perlmutter_Hirn3,Gao_Hirn,Perlmutter_Hirn4,Zou_Lerman} and manifolds \cite{Perlmutter_Hirn3,Perlmutter_Hirn2}.

Scattering transforms have demonstrated their broad applicability across a wide range of domains and tasks. The deterministic transform has been applied to audio classification \cite{Lostanlen_Mallat1,Lostanlen_Mallat3,Anden_Mallat1,Anden_Mallat2, Anden_Mallat3,Lostanlen_Thesis}, image classification \cite{Bruna_Thesis,Bruna_Mallat2,Oyallon_Thesis,Oyallon,Oyallon_Mallat2,Oyallon_Mallat1,Pekala_Thesis, Sifre_Thesis,Zarka_Mallat}, generation of music \cite{Andreux_Mallat} and images \cite{Angles_Mallat}, quantum energy analysis \cite{Eickenberg_Hirn_Mallat, Hirn_Mallat1}, classification \cite{FourierScat} and reconstruction \cite{hyperskin} of hyperspectral images, detection of medical anomalies \cite{retinal,heart,Parksinson}, and cosmological analysis \cite{gravity,cosmo_param}. Meanwhile, graph scattering transforms have been used for detection of anomalous traffic patterns \cite{traffic} and classification of graph data \cite{Gao_Hirn}, while manifold scattering transforms have been used for a variety of geometric learning tasks \cite{Perlmutter_Hirn2}. Open-source software packages which implement these scattering transforms in different settings are readily available \cite{kymatio,FourierScat, Perlmutter_Hirn4}.

However, while the above applications predominantly target deterministic data regimes, many real-world problems are inherently stochastic in nature, and it is important to remember that this is a setting for which the scattering transform was originally conceived. In fact, the wavelet scattering transform was used by Mallat for the analysis of strictly stationary processes in which the underlying finite-dimensional distributions are time-independent \cite{MallatOrig}. Furthermore, it was applied to texture analysis \cite{Bruna_Thesis,Bruna_Mallat1,Bruna_Mallat2,Lostanlen_Thesis,Sifre_Mallat1,Sifre_Mallat2,Sifre_Mallat3}, as well as the analysis of other kinds of random processes \cite{brochard_thesis, brochard2019statistical, intermittent,MOREL,Hirn_stats}. In this regard, it is also important to have in mind that convolutional neural networks (CNNs) have been successfully applied in stochastic settings, as they have been used for predicting meteorological data \cite{meteorological}, forecasting gold prices \cite{gold}, creating flash flood probability maps \cite{flash_floods}, classifying stochastic processes \cite{stochastic}, and forecasting the generation of electrical power \cite{electricity}.
However, in the case of scattering transform applications, mainly transforms which use wavelet-based filters have been considered, with only a single exception that we are aware of, \cite{Hirn_stats}.

The purpose of this paper is to provide a systematic extension of the notion of the scattering transform for strictly stationary processes, to allow the use of general convolutional filters, and to support it with the necessary theoretical foundations. The diversity of scattering transforms is one of their most important and valuable features, allowing a broad range of potential applications, and it is one of the main goals of this paper to extend that diversity to stochastic applications. The outline of the rest of the paper is as follows. In Section 2, we provide several preliminary results on strictly stationary processes. In Section 3, we extend the scattering transforms and prove that they have similar properties as in the wavelet case. In Section 4, we specifically consider a time-frequency-based scattering transform, show that it has properties similar to the deterministic case, and compare the outputs of the time-frequency and wavelet scattering transforms. We also refer the readers to \cite{Kolstoe_thesis} for additional remarks and technical details.

\section{Setup and Preliminaries}

\subsection{Notation}\label{notation}

For $x,y\in \R^d$, let $x\cdot y$ denote the Euclidean inner product and $|x|$ the Euclidean norm. For $z\in \C$, we only slightly abuse this notation when we use $|z|$ for the modulus, and we write $\text{Re}(z)$ to be the real part of $z$ and $\text{Im}(z)$ to be the imaginary part. For $R>0$, $x\in \R^d$, we define the ball $B_R(x)\coloneq \left\{y\in \R^d:|y-x|<R\right\}$ and the cube $Q_R(x)\coloneq \{y\in\R^d: |y_i-x_i|<R,  i=1,\ldots,d\}$. 

Let $\Omega$ be a set and $\mathcal{F}$ a $\sigma$-algebra of subsets of $\Omega$ (see \cite{Benedetto_Czaja}). We say a $\sigma$-additive set function $P:\mathcal{F}\to [0,\infty]$ is a measure and we say $(\Omega,\mathcal{F},P)$ is a measure space. If $P(\Omega)=1$, we say $P$ is a probability measure and $(\Omega,\mathcal{F},P)$ is a probability space. For $A\in\mathcal{F}$, we say that $A$ occurs $P$-almost surely, or $P$-a.s., if $P(\Omega\setminus A) = 0$. If $\mathcal{X}$ is a topological space, we let $\mathcal{B}(\mathcal{X})$ denote the Borel $\sigma$-algebra generated by the open subsets of $\mathcal{X}$. We call a measure $\mu:\mathcal{B}(\mathcal{X})\to [0,\infty]$ a Borel measure, and $(\mathcal{X},\mathcal{B}(\mathcal{X}),\mu)$ is a Borel measure space. We say a measure $\mu$ is bounded if $\mu(\mathcal{X})<\infty$. In the special case that $\mathcal{X} = \R^d$ or $\C$, we denote the measure as $m$, the Lebesgue measure. 

For a function $f:\R^d\to\C$ (or $f:\R^d\to\R^d$), we denote $\|f\|_{L^p}^p\coloneq\int_{\R^d}|f|^p\text{d}x$ for $1\leq p<\infty$ (where we use $\text{d}x$ in place of the Lebesgue measure $\text{d} m$) and $\|f\|_{L^\infty}\coloneq\inf\{T>0:m(|f|\geq T)=0\}$. For $1\leq p\leq \infty$, we say $f\in L^p(\R^d)$ if $\|f\|_{L^p}<\infty$. Given a countable indexing set $\mathcal{P}$, we say $\{f_p\}_{p\in\mathcal{P}}\in l^2L^2(\R^d)$ if $\sum_{p\in\mathcal{P}}\|f_p\|_{L^2}^2<\infty$. We say $f\in C^1(\R^d)$, or $f$ is $C^1(\R^d)$, if $f$ is continuously differentiable on $\R^d$.

For a function $f\in L^1\left(\R^d\right)\cap L^2\left(\R^d\right)$, we define its Fourier transform
\[
\widehat{f}(\xi) \coloneq \int_{\R^d}f(x)e^{-2\pi i x\cdot\xi}\text{d}x.
\]
We can extend this definition in the usual way as an isometry on $L^2\left(\R^d\right)$ \cite{Benedetto}. Let $\mathcal{S}(\R^d)$ be the set of Schwartz functions on $\R^d$, i.e., functions $f:\R^d\to\C$ such that, for all $\alpha,\beta\in \Z^d$ with $\alpha_i,\beta_i\geq 0$ for all $i=1,\ldots,d$, 
\[
\sup\limits_{x\in\R^d} \left|x_1^{\alpha_1}\cdots x_d^{\alpha_d}(\partial_1^{\beta_1}\cdots\partial_d^{\beta_d}f)(x) \right|<\infty.
\]

For a function $f:\R^d\to\C$, we define its support, $\supp(f)\coloneq\overline{\left\{x\in\R^d:f(x)\neq0\right\}}$, where $\overline{A}$ denotes the topological closure of a set $A$. We say $f\in L^2(\R^d)$ is $R$-bandlimited for some $R>0$ if $\text{supp}(\widehat{f}\hspace{0.07cm})\subseteq Q_R(0)$, and we say $f$ is bandlimited if $\widehat{f}$ has compact support. We say that $f$ is $(\varepsilon,R)$-bandlimited for $R>0$ and $\epsilon \in [0,1)$ if $(1-\varepsilon)\|f\|_{L^2}\leq \Norm{\widehat{f}}_{L^2( Q_R(0))}$. Note that, by the Plancherel Theorem, any function $f\in L^2$ is $(\varepsilon,R)$-bandlimited for some pair $R,\varepsilon$.

\subsection{Scattering Transforms for Deterministic Functions}\label{scat_determ}

We recall the definition of general scattering transforms for deterministic functions \cite{WiatowskiBIG}. Let $\Lambda$ be a countable indexing set such that $0\not\in\Lambda$ (e.g., $\Lambda = \Z^d\setminus\{0\})$).

\begin{definition}\label{semi_discrete_bessel_sequence}
For an indexing set $\Lambda$ with $0\not\in\Lambda$, we say that the sequence $\mathcal{G}\coloneq \{g_\lambda\}_{\lambda\in\Lambda}\cup\{g_0\}\subseteq L^1(\R^d)\cap L^2(\R^d)$ is a \textit{semi-discrete Bessel sequence} if 
\[
|\widehat{g_0}(\xi)|^2 + \sum_{\lambda\in \Lambda}|\widehat{g_\lambda}(\xi)|^2 \leq 1 \text{ for all }\xi\in\R^d.
\]
\end{definition}
By the Plancherel Theorem this is equivalent to the fact that, for all $f\in L^2(\R^d)$,
\[
\|f*g_0\|_2^2 + \sum_{\lambda\in\Lambda}\|f*g_\lambda\|_2^2 \leq \|f\|_{2}^2. 
\]

For $k\in \N$, let $\Lambda^k=\overbrace{\Lambda\times\cdots\times\Lambda}^{k \text{ times}}$. Also, define $\Lambda^0 = \{\varnothing\}$. We refer to $p = (\lambda_1,\ldots,\lambda_k)\in \Lambda^k$ as a \textit{path}. Let $\mathcal{P}=\bigcup\limits_{k=0}^\infty \Lambda^k$ be the set of all paths. To define the scattering transform, we first define the scattering propagator.

\begin{definition}\label{prop_orig_determ}
Given a path $p\in \Lambda^k$, the scattering propagator $U[p]:L^2(\R^d)\to L^2(\R^d)$ for $f\in L^2(\R^d)$ is inductively defined by
\begin{equation}
    U[p]f(x) = 
    \begin{cases}
        f(x), & k=0, \\
        \left|U[\lambda_1,\ldots,\lambda_{k-1}]f*g_{\lambda_k}(x)\right|, & k\geq 1.
    \end{cases}
\end{equation}
\end{definition}
Now, we define the scattering transform.
\begin{definition}\label{scat_orig_determ}
For $f\in L^2(\R^d)$, the scattering transform $S[\mathcal{P}]:L^2(\R^d)\to l^2L^2(\R^d)$ is defined by
\begin{equation}
    S[\mathcal{P}]f(x)=\{U[p]f*g_0(x):p\in \mathcal{P}\}.
\end{equation}
\end{definition}

\subsection{Strictly Stationary Processes}\label{strict_stationary}

Let $(\Omega,\mathcal{F},P)$ be a probability space, and let $(\R^d,\mathcal{B}(\R^d),m)$ be our parameter space. Let $X:\Omega\times \R^d \rightarrow \C$ (or $\R^d$) be a random field. We define strict stationarity of $\{X(\omega,t):\omega\in\Omega, t\in\R^d\}$ analogously to \cite{stationary}.

\begin{definition}
    A random field $X:\Omega\times \R^d\rightarrow\C$ or $\R^d$ is strictly stationary if, for all $k\in \N$, $t_1,\ldots,t_k,s\in \R^d$, and $S_1,\ldots,S_k \in \mathcal{B}(\C)$ (or $\mathcal{B}(\R^d)$), we have:
\[
P(X(\cdot,t_1)\in S_1,\ldots,X(\cdot,t_k)\in S_{k}) = P(X(\cdot,t_1+s)\in S_1,\ldots,X(\cdot,t_k+s)\in S_{k}). 
\]
\end{definition}
Unless otherwise specified, from this point forward, we shall denote strictly stationary processes with codomain $\C$ with capital Latin letters, e.g., $X$ or $Y$, and we will denote strictly stationary processes with codomain $\R^d$ with lowercase Greek letters, e.g., $\tau$.

We will assume that $X$ has finite second moments, i.e., $\E(|X(\cdot,t)|^2)<\infty$ for all $t\in\R^d$; note that the second moment is constant in time by strict stationarity. We also assume $X$ is \textit{mean square continuous}: for all $t\in \R^d$,
\begin{equation}
\lim\limits_{s\to 0}\E\left[|X(\cdot,t)-X(\cdot,t+s)|^2 \right]=0.
\end{equation} 
By Theorem 2.6 of \cite{Doob}, the mean square continuity of $X$ implies that there exists a modification of $X$ that is jointly measurable in $(\omega,t)$. We shall always assume that we are working with such a modification.

%https://math.stackexchange.com/questions/1757230/linear-transform-of-a-strictly-stationary-time-series

The \textit{autocorrelation function} $R_X:\R^d\to \C$ of a strictly stationary process $X$ is defined by:
\begin{equation}
    R_X(s) = \E\left[X(\cdot,s+t)\overline{X(\cdot, t)}\right] \text{ for all }s\in \R^d,
\end{equation}
where the expectation is independent of $t$ by strict stationarity of $X$. As $X$ is mean square continuous, $R_X$ is uniformly continuous \cite{stationary}. Also note that $|R_X(s)|\leq R_X(0) = \E\left[|X(\cdot,t)|^2\right]$ and $R_X$ is positive semi-definite, i.e., $\overline{R_X(s)} = R_X(-s)$ for all $s\in\R^d$ and, for all $n\in \N$, $s_1,\ldots,s_n\in \R^d$, and $a_1,\ldots,a_n\in \C$:
\[
\sum_{i,j=1}^n a_iR_X(s_i-s_j)\overline{a_j} \geq0.
\]

We recall a special case of Bochner's Theorem:

\begin{theorem}\label{Bochner_thm}(Bochner's Theorem \cite{Bochner})
    Let $h:\R^d\to\C$ be continuous and positive semi-definite. Then, there exists a bounded Borel measure $\mu$ on $\mathcal{B}(\R^d)$ such that, for all $s\in\R^d$
    \begin{equation*}
        h(s)=\int_{\R^d}e^{2\pi i\xi\cdot s}\text{d}\mu(\xi).
    \end{equation*}
\end{theorem}

In particular, if we apply Bochner's Theorem to $R_X$, we see that there exists a bounded Borel measure $\mu_X$ on $\R^d$ such that
\begin{equation}
R_X(s) = \int\limits_{\R^d} e^{2\pi i \xi\cdot s}\text d \mu_X(\xi).
\end{equation}

For fixed $\omega\in \Omega$, we call the function $t\mapsto X(\omega,t)$ a \textit{sample path} or \textit{realization} of $X$. Given two strictly stationary processes $X:\Omega\times\R^d\rightarrow \C$ and $Y: \Omega\times\R^d\rightarrow \C$ (or $\R^d$), we say that they are \textit{jointly strictly stationary} if the process $X\times Y:\Omega\times\R^d\rightarrow \C\times \C$ is also strictly stationary, and similarly for $\R^d\times\R^d$-valued processes. 

\subsection{Operators that Preserve Strict Stationarity}

If $(\mathcal{X},\mathcal{B}(\mathcal{X}),\mu)$ is a Borel measure space and $g:\C\to \mathcal{X}$ is measurable then $g(X)$ is strictly stationary. In particular, we have that $|X|$ is strictly stationary. Similarly, if $X,Y$ are jointly strictly stationary, then $X+Y$ is also strictly stationary. If, in addition, $X,Y$ are both mean square continuous, then $|X|$ and $X+Y$ are also both mean square continuous.

Suppose $g\in L^1(\R^d)\cap L^2(\R^d)$. We define the convolution in the usual way, i.e., for $\omega\in\Omega,t\in\R^d$,
\[
X*g(\omega,t) = \int\limits_{\R^d} X(\omega,s)g(t-s)\text d s.
\]
Applying Fubini's theorem (which we can do since we are assuming $X$ is jointly measurable), note that
\begin{equation}\label{Fubini_conv}
\E\left(\hspace{0.1cm}\int\limits_{\R^d}|X(\omega,s)||g(t-s)|\text{d}s\right)=\E\left[|X(\cdot,0)|\right]\int\limits_{\R^d}|g(t-s)|\text{d}s < \infty,
\end{equation}
so $X*g$ is jointly measurable and for each $t\in\R^d$ is well defined $P$-a.s. Moreover, the definition of $X*g(\cdot,t)$ does not depend on the choice of modification of $X$, up to a null set which depends on $t$.

We note several basic properties of $X*g$.

\begin{proposition}
    Let $X:\Omega\times\R^d\to\C$ be a mean square continuous, strictly stationary process, and suppose $g\in L^1(\R^d)\cap L^2(\R^d)$. Then, $X*g$ has the following properties:
    \begin{enumerate}[ {(}1{)} ]
        \item $\E\left[X*g(\cdot,t) \right] = \E[X(\cdot,t)] \int\limits_{\R^d}g(x)\text d x$;
        \item $\E\left[|X*g(\cdot,t)|\right] \leq \E\left[|X(\cdot,t)|\right] \|g\|_{L^1}$;
        \item $\E\left[|X*g(\cdot,t)|^2\right]\leq \E\left[|X(\cdot,t)|^2\right]\|g\|_{L^1}^2$;
        \item $\lim\limits_{s\to 0}\E\left[|X*g(\cdot,t)-X*g(\cdot,t+s)|^2\right]=0$ \text{ for all }$t\in\R^d$;
        \item $R_{X*g}(s) = \int\limits_{\R^d}e^{2\pi i \xi\cdot s}|\widehat{g}(\xi)|^2\text{d}\mu_X(\xi)$ \text{ for all }$s\in\R^d$.
    \end{enumerate}
    \label{weak_stat_conv}
\end{proposition}

The proof of this proposition is straightforward. The proof of part (1) in the case $d=1$ can be found in Chapter 9.2 of \cite{Papoulis} and is easily extendable to arbitrary $d$; Parts (2)-(4) are proved by a similar argument (also see Equation \ref{Fubini_conv}). The proof of part (5) in the case $d=1$ can be found in Chapter 11.9 of \cite{Doob}, and it is easily generalizable to our case. 

Note that part (3) of the proposition implies that $X*g$ has finite second moments and part (4) implies that $X*g$ is mean square continuous. However, the strict stationarity of $X$ leads to stronger results, including that $X*g$ is strictly stationary.

\begin{proposition}
    Let $X:\Omega\times\R^d\to\C$ be a mean square continuous, strictly stationary process, and suppose $g\in L^1(\R^d)\cap L^2(\R^d)$. Then, $X*g$ has the following properties:
    \begin{enumerate}[ {(}1{)} ]
        \item $X*g$ is strictly stationary;
        \item $X$ and $X*g$ are jointly strictly stationary;
        \item Suppose further that $g$ is continuous and there exist constants $C,\alpha>0$ such that for all $t\in \R^d$
        \[
        |g(t)|\leq \frac{C}{|t|^{d+\alpha}+1}.
        \]
        Then, $P$-a.s. $X*g(\omega,t)$ is a continuous function of $t$. 
    \end{enumerate}
    \label{stat_conv}
\end{proposition}
%part(1) is well-known in the literature, and the proof is readily found in the discrete time setting (see \textit{insert}). 

For the reader's convenience, we provide a proof of Proposition \ref{stat_conv} in the Appendix. Combining Propositions \ref{weak_stat_conv} and \ref{stat_conv}, we see that $X*g$ is a mean square continuous, strictly stationary process. 

Now, let $\tau:\Omega\times\R^d\to\R^d$ be strictly stationary such that, $P$-a.s., $\tau(\omega,\cdot)$ is a $C^1(\R^d)$ function in $t\in\R^d$ satisfying $||\grad \tau(\omega,\cdot)||_{L^\infty(\R^d)} <1$ (where $\grad \tau$ denotes the differential of $\tau$ in the second variable). In particular, $P$-a.s. $t\mapsto t-\tau(\omega,t)$ is a diffeomorphism. On page 1371 of \cite{MallatOrig}, it was claimed that if $X,\tau$ are independent, strictly stationary process with $\tau$ satisfying the assumptions above, then the random rime change of $X$ defined by $X_\tau(\omega,t)\coloneq X(\omega,t-\tau(\omega,t))$ is itself a strictly stationary process. This is relatively easy to show if $\tau$ $P$-a.s. takes at most countably many values, i.e., there exists a countable set $\mathcal{A}\subseteq \R^d$ such that $P(\tau(\cdot,t)\in \mathcal{A}) = 1$ for all $t\in\R^d$; see Proposition \ref{tau_stationary_countable}. Note that, in this case, the assumption that $\tau$ $P$-a.s. has continuously differentiable realizations will imply that $\tau$ is $P$-a.s. constant in $t$. 

\begin{proposition}
    Let $X:\Omega\times\R^d\to \C$ and $\tau:\Omega\times\R^d\to\R^d$ be strictly stationary processes such that $X$ is mean square continuous and $P$-a.s. $\tau(\omega,\cdot)$ is a $C^1(\R^d)$ function in $t$ satisfying $||\grad \tau(\omega,\cdot)||_{L^\infty(\R^d)} <1$. Suppose further that $X$ and $\tau$ are independent and that $\tau$ $P$-a.s. takes countably many values. Then,
    \begin{enumerate}[ {(}1{)} ]
        \item $X_\tau(\omega,t)\coloneq X\left(\omega,t-\tau(\omega,t)\right)$ is a strictly stationary process, for $\omega\in\Omega,t\in\R^d$;
        \item $\E\left[|X_\tau(\cdot,t)| \right] = \E\left[|X(\cdot,t)\right|]$ for $t\in\R^d$;
        \item $\E\left[|X_\tau(\cdot,t)|^2\right] = \E\left[|X(\cdot,t)|^2\right]$ for $t\in\R^d$;
        \item $\lim\limits_{s\to 0}\E\left[|X_\tau(\cdot,t)-X_\tau(\cdot,t+s)|^2\right]=0$ \text{ for all }$t\in\R^d$;
        \item $X$ and $X_\tau$ are jointly strictly stationary. 
    \end{enumerate}
    \label{tau_stationary_countable}
\end{proposition}

However, $X_\tau$ need not be strictly stationary if $\tau$ takes more than countably many values, as shown by the following example.
\begin{example}\label{counter_ex}

    Let $(\Omega,\mathcal{F},P)$ be a probability space, and let $Y:\Omega\times\R\to\C$ be a strictly stationary process such that $|Y(\omega,t)|\leq 1$ for all $\omega\in\Omega,t\in\R$. Let $\theta$ be uniformly distributed on $(0,2\pi)$ and independent from $Y$, and define $\tau:\Omega\times\R\to\R$ by $\tau(\omega,t)\coloneq\frac{1}{2}\cos(t+\theta(\omega))$. It is easy to check that $\tau$ is strictly stationary and satisfies $\|\frac{\text{d}}{\text{d}t}\tau(\omega,\cdot)\|_{L^\infty(\R^d)} = \frac{1}{2}$ $P$-a.s. 

    For $\omega\in A\coloneq\{\omega\in\Omega:\theta(\omega)\in [0,\frac{\pi}{2}]\}$, notice that $\tau(\omega,0)\in [0,\frac{1}{2}]$. Define a new strictly stationary process $X:\Omega\times\R\to\C$ by 
    \[X(\omega,t)\coloneq
    \begin{cases}
        2, & \omega \in A \text{ and } t = -\tau(\omega,0), \\
        Y(\omega,t),& \text{otherwise.}
    \end{cases}
    \]
    For each $t\in \R$, notice that $P(\omega\in A,-\tau(\omega,0)=t)=0$ because $\theta$ is uniformly distributed. Hence, we see that $X(\omega,t)=Y(\omega,t)$ $P$-a.s. for each $t\in\R$. In particular, this implies that $X$ remains strictly stationary and that $X,\tau$ are independent.

    Now, consider $X_\tau$; at $t=0$, we have $X_\tau(\omega,0) = X(\omega,-\tau(\omega,0))$. If $\omega\in A$, then $X(\omega,-\tau(\omega,0))=2$. However, for $t$ sufficiently large, $t-\tau(\omega,t)>2$ for all $\omega\in\Omega$ and so $|X(\omega,t-\tau(\omega,t))|=|Y(\omega,t-\tau(\omega,t))|\leq 1$. Since $A$ has positive probability, this contradicts strict stationarity of $X_\tau$, as $\mathbb{P}(X_\tau(\cdot,0)=2) >0$ and $\mathbb{P}(X_\tau(\cdot,t)=2)=0$ for all sufficiently large $t\in\R$. 
     
\end{example}

In order to overcome the limitations posed by this counterexample, it will be enough to assume that $P$-a.s. the sample paths of $X$, i.e., the functions $t\mapsto X(\omega,t)$, are continuous; see Proposition \ref{tau_stationary_continuous} and cf. Proposition \ref{tau_stationary_countable}. Notice that, in this example, $\tau$ takes uncountably many values and $X$ does not $P$-a.s. have continuous sample paths. Whether these are the only sets of conditions which ensure the results of these propositions, and in particular that $X_\tau$ is strictly stationary, remains an open problem.

\begin{proposition}
    Let $X:\Omega\times\R^d\to \C$ and $\tau:\Omega\times\R^d\to\R^d$ be strictly stationary processes such that $X$ is mean square continuous and $P$-a.s. $\tau(\omega,\cdot)$ is a $C^1(\R^d)$ function in $t$ satisfying $||\grad \tau(\omega,\cdot)||_{L^\infty(\R^d)} <1$. Suppose further that $X$ and $\tau$ are independent and that $X$ $P$-a.s. has continuous sample paths. Then,
    \begin{enumerate}[ {(}1{)} ]
        \item $X_\tau(\omega,t)\coloneq X\left(\omega,t-\tau(\omega,t)\right)$ is a strictly stationary process, for $\omega\in\Omega,t\in\R^d$;
        \item $\E\left[|X_\tau(\cdot,t)| \right] = \E\left[|X(\cdot,t)|\right]$ for $t\in\R^d$;
        \item $\E\left[|X_\tau(\cdot,t)|^2\right] = \E\left[|X(\cdot,t)|^2\right]$ for $t\in\R^d$;
        \item $\lim\limits_{s\to 0}\E\left[|X_\tau(\cdot,t)-X_\tau(\cdot,t+s)|^2\right]=0$ \text{ for all }$t\in\R^d$;
        \item $X$ and $X_\tau$ are jointly strictly stationary.
    \end{enumerate}
    \label{tau_stationary_continuous}
\end{proposition}

Propositions \ref{tau_stationary_countable} and \ref{tau_stationary_continuous} give us conditions under which $X_\tau$ is a mean square continuous, strictly stationary process. For the proof of these propositions, see the Appendix.

\section{Stationary Scattering Transform}

Now, we introduce the scattering transform for strictly stationary processes. This definition is a generalization of the definition in \cite{MallatOrig}, where only wavelet-based convolutional filters were considered, to more general filters, cf. \cite{WiatowskiBIG}. Note that this definition is similar in structure to the one in Section \ref{scat_determ}, except now we consider the scattering transform of strictly stationary random processes instead of deterministic functions.

Let $\Lambda$ be an a countable indexing set such that $0\not\in\Lambda$.
\begin{definition}\label{Bessel}

We say $\mathcal{G}=\{g_\lambda\}_{\lambda\in \Lambda}\cup \{g_0\}\subseteq L^1(\R^d)\cap L^2(\R^d)$, for some indexing set $\Lambda$, $0\not\in\Lambda$, is a semi-discrete Bessel sequence, if,
\[
|\widehat{g_0}(\xi)|^2 +  \sum_{\lambda \in \Lambda}|\widehat{g_\lambda}(\xi)|^2 \leq 1 \text{ for all }\xi\in\R^d.
\]
\end{definition}

For $k\in\N$, let $\Lambda^k\coloneq\overbrace{\Lambda\times\cdots\times\Lambda}^{k \text{ times}}$, and define $\Lambda^0\coloneq\{\varnothing\}$. We call $p= (\lambda_1,\ldots,\lambda_k)\in \Lambda^k$ a path. Let $\mathcal{P}=\bigcup\limits_{k=0}^\infty \Lambda^k$ be the set of all paths. We next define the scattering propagator (cf. Definition \ref{prop_orig_determ}).

\begin{definition}
Let $p\in \Lambda^k$ be a path and let $X:\Omega\times \R^d\to\C$ be a mean square continuous, strictly stationary process. The stationary scattering propagator $U[p]$ of $X$ is defined by
\begin{equation*}
    U[p]X(\omega,t) =
    \begin{cases}
        X(\omega,t), &  k=0,\\
        \left|U[\lambda_1,\ldots,\lambda_{k-1}]X*g_{\lambda_k}(\omega,t)\right|, &  k\geq 1.
    \end{cases}
\end{equation*}
\end{definition}

We now define the stationary scattering transform (cf. Definition \ref{scat_orig_determ}).
\begin{definition}\label{stat_scat_def} 
For $X:\Omega\times\R^d\to\C$, a mean square continuous, strictly stationary process, the stationary scattering transform $S[\mathcal{P}]$ of $X$ is defined by
\begin{equation}
    S[\mathcal{P}]X(\omega,t) = \{U[p]X*g_{0}(\omega,t):p \in \mathcal{P}\}.
    \label{scat_def}
\end{equation}
\end{definition}

Note that, since convolutions and modulus preserve strict stationarity and mean square continuity, $U[p]X$ and $U[p]X*g_0$ are strictly stationary and mean square continuous for all paths $p\in\mathcal{P}$. We define the \textit{energy} of $S[\mathcal{P}]X$ as 
\begin{equation}\label{energy}
    \E\left[|S[\mathcal{P}]X(\cdot,t)|^2 \right]\coloneq \sum_{p\in \mathcal{P}}\E\left[|U[p]X*g_0(\cdot,t)|^2 \right].
\end{equation}
Note that, by strict stationarity, all expectations are independent of $t\in\R^d$. By Corollary \ref{cor_bound}, we will see that $S[\mathcal{P}]$ maps a mean square continuous, strictly stationary process $X$ to a sequence of mean square continuous, strictly stationary processes satisfying $\E\left[S[\mathcal{P}]X(\cdot,t)|^2\right]<\infty$.

\subsection{Non-Expansiveness}

The stationary scattering transform has many of the same properties as the deterministic scattering transform. First, we have that the stationary scattering transform is non-expansive:
\begin{theorem}
    For any jointly strictly stationary processes $X, Y:\Omega\times\R^d\to\C$ which are mean square continuous, we have 
    \begin{equation}
        \E(|S[\mathcal{P}]X(\cdot,t) - S[\mathcal{P}]Y(\cdot,t)|^2)\leq \E(|X(\cdot,t)-Y(\cdot,t)|^2) \text{, for all }t\in\R^d.
    \end{equation}
    \label{lip_thm}
\end{theorem}

\begin{proof}
    Fix a path $p \in \Lambda^k$, and define $X_p(\omega,t) \coloneq U[p]X(\omega,t)$ and $Y_p(\omega,t) \coloneq U[p]Y(\omega,t)$. Following a similar proof as in Proposition \ref{stat_conv} part (2), we see that $X_p$ and $Y_p$ are jointly strictly stationary for all $p$.
    
    For $s\in\R^d$, let $R_p(s) = \mathbb{E}\left[(X_p-Y_p)(\cdot,s+t) \overline{(X_p-Y_p)(\cdot,t)} \right]$ denote the autocorrelation function of $X_p-Y_p$. By Bochner's Theorem (Theorem \ref{Bochner_thm}), since $X_p-Y_p$ is strictly stationary and mean square continuous, there exists a bounded Borel measure $\mu_p$ such that
    \[
    R_p(s) = \int\limits_{\R^d}e^{2\pi i \xi\cdot s}\text d \mu_p(\xi).
    \]
    In particular, we have
    \[
    \E\left[|X_p(\cdot,t)-Y_p(\cdot,t)|^2\right] = R_p(0) = \int_{\R^d}\text d \mu_p(\xi).
    \] 
    Next, fix $\lambda_{k+1}\in\Lambda$ and note that 
    \begin{align*}
    |U[\lambda_{k+1}] X_p(\omega,t) - U[\lambda_{k+1}] Y_p(\omega,t)| =& \left||X_p*g_{\lambda_{k+1}}(\omega,t)| - |Y_p*g_{\lambda_{k+1}}(\omega,t)|\right|\\
    \leq &|X_p*g_{\lambda_{k+1}}(\omega,t) -Y_p*g_{\lambda_{k+1}}(\omega,t)|,
    \end{align*}
    $P$-a.s. for each $t\in\R^d$ by the triangle inequality. Using this inequality and Proposition \ref{weak_stat_conv} part (5), we have that
    \begin{align*}
        &\hspace{0.1cm}\E\left[|X_p*g_0(\cdot,t)-Y_p*g_0(\cdot,t)|^2 \right]+ \sum_{\lambda_{k+1}\in \Lambda}\E\left[|U[\lambda_{k+1}]X_p(\cdot,t) - U[\lambda_{k+1}]Y_p(\cdot,t)|^2 \right] \\
        \leq &\hspace{0.1cm} \E\left[|X_p*g_0(\cdot,t)-Y_p*g_0(\cdot,t)|^2 \right] + \sum_{\lambda_{k+1}\in \Lambda}\E\left[|X_p*g_{\lambda_{k+1}}(\cdot,t) - Y_p*g_{\lambda_{k+1}}(\cdot,t)|^2 \right]\\
        = & \int_{\R^d}|\widehat{g_0}(\xi)|^2\text d \mu_p(\xi) + \sum_{\lambda_{k+1}\in \Lambda} \int_{\R^d} |\widehat{g_{\lambda_{k+1}}})(\xi)|^2\text d \mu_p(\xi)\\
        \leq & \int_{\R^d} 1 d\mu_p(\xi) = \E\left[|X_p(\cdot,t)-Y_p(\cdot,t)|^2\right].
    \end{align*}
    Summing over all $p\in\Lambda^k$ and recalling that every $q\in \Lambda^{k+1}$ can be decomposed as $q=(p,\lambda_{k+1})$ for $p\in \Lambda^k$ and $\lambda_{k+1}\in\Lambda$, we can rewrite the above as 
    \begin{align*}
        &\sum_{p\in \Lambda^k}\E\left[|X_p*g_0(\cdot,t)-Y_p*g_0(\cdot,t)|^2 \right] + \sum_{q\in\Lambda^{k+1}} \mathbb E\left[|U[q]X(\cdot,t) - U[q]Y(\cdot,t)|^2 \right]\\
        \leq & \sum_{p\in\Lambda^k} \E\left[|U[p]X(\cdot,t) - U[p]Y(\cdot,t)|^2\right].
    \end{align*}
    Rearranging and summing over paths of lengths $k$ from $0$ to $K$, we get by a telescoping argument that
    \begin{align*}
        &\sum_{k=0}^K \sum_{p\in \Lambda^k} \E\left[|U[p]X*g_0(\cdot,t)-U[p]Y*g_0(\cdot,t)|^2\right]\\
        \leq &\sum_{k=0}^K\left(\sum_{p\in\Lambda^k}\E\left[|U[p]X(\cdot,t)-U[p]Y(\cdot,t)|^2\right] -  \sum_{p\in\Lambda^{k+1}}\E\left[|U[p]X(\cdot,t)-U[p]Y(\cdot,t)|^2\right]\right)\\
        =& \sum_{p\in\Lambda ^0}\E\left[|U[p]X(\cdot,t)-U[p]Y(\cdot,t)|^2\right] -  \sum_{p\in\Lambda ^{K+1}}\E\left[|U[p]X(\cdot,t)-U[p]Y(\cdot,t)|^2\right]\\
        \leq&\hspace{0.1cm} \E\left[|X(\cdot,t)-Y(\cdot,t)|^2\right],
    \end{align*}
    given that $\Lambda^0=\{\varnothing\}$. Thus, we see that
    \begin{align*}
        \E(|S[\mathcal{P}]X(\cdot,t) - S[\mathcal{P}]Y(\cdot,t)|^2) =&\lim\limits_{K\to\infty}\sum_{k=0}^K \sum_{p\in \Lambda^k} \E\left[|U[p]X*g_0(\cdot,t)-U[p]Y*g_0(\cdot,t)|^2\right]\\
         \leq  &\hspace{0.1cm}\E\left[|X(\cdot,t)-Y(\cdot,t)|^2\right]
    \end{align*}
\end{proof}

As an immediate consequence, the stationary scattering transform is bounded.
\begin{corollary}
    For all strictly stationary processes $X:\Omega\times\R^d\to \C$ which are mean square continuous, we have
    \begin{equation}
        \E\left[|S[\mathcal{P}]X(\cdot,t)|^2\right]\leq \E\left[|X(\cdot,t)|^2\right] \text{, for all }t\in\R^d.
    \end{equation}
    \label{cor_bound}
\end{corollary}
\begin{proof}
    Apply Theorem \ref{lip_thm} with $Y\equiv 0$.
\end{proof}

\subsection{Mean Square Continuity}

As mentioned previously, every individual output $U[p]X*g_0$ of the stationary scattering transform is mean square continuous. However a stronger version of mean square continuity in terms of the energy (see Equation \ref{energy}) of the stationary scattering transform can be proven. Moreover, we can prove results on how fast this energy goes to $0$ as the shift $s$ goes to $0$.

\begin{theorem}\label{translation}
    Let $X:\Omega\times\R^d\to\C$ be a mean square continuous, strictly stationary process. 
    \begin{enumerate}[ {(}1{)} ]
        \item For all $t\in \R^d$,
        \begin{equation}\label{stat_scat_msc}
            \lim\limits_{s\to 0}\E\left[|S[\mathcal{P}]X(\cdot,t)-S[\mathcal{P}]X(\cdot,t+s)|^2 \right] = 0.
        \end{equation}
        That is, the strictly stationary process $S[\mathcal{P}]X$ (which takes values in the Hilbert space $l^2(\mathcal{P})$) is mean square continuous.

        \item Suppose $g_0\neq 0$. There exists a Borel measure $\widetilde{\mu}$ (depending on $X$) such that, for all $R>0$ and all $j\in \{1,\ldots,d\}$, if $s\in \R^d$ with $|s_j|<\frac{1}{4R}$ and $s_i=0$ for $i\neq j$, then 
        \begin{equation}\label{decay_lower}
            \E\left[|S[\mathcal{P}]X(\cdot,t)-S[\mathcal{P}]X(\cdot,t+s)|^2 \right] \geq \pi^2|s_j|^2 \int\limits_{B_R(0)}|\xi_j|^2|\widehat{g_0}(\xi)|^2\text{d}\widetilde{\mu}(\xi).
        \end{equation}
        In particular, if $\E\left[|S[\mathcal{P}]X(\cdot,t)-S[\mathcal{P}]X(\cdot,t+s)|^2\right]$ is not identically $0$ in $s$, then Equation \ref{stat_scat_msc} can't converge to $0$ faster than quadratically in $|s|$ as $s\to 0$.

        \item Suppose $g_0$ is bandlimited (i.e., $\widehat{g_0}$ has compact support), and let $D=\sup\{|\xi|:\xi\in\supp(\widehat{g_0})\}$. Then, for all $t,s\in\R^d$,
    \begin{equation}\label{decay_upper}
        \E\left[|S[\mathcal{P}]X(\cdot,t)-S[\mathcal{P}]X(\cdot,t+s)|^2 \right]\leq 4\pi^2 D^2|s|^2\E\left[|X(\cdot,t)|^2\right].
    \end{equation}
    Thus, the limit in Equation \ref{stat_scat_msc} decays to $0$ quadratically in $|s|$. 
    \end{enumerate}
\end{theorem}

\begin{proof}[Proof of part (1)]
    Similarly to the proof of Theorem \ref{lip_thm}, for each $p\in \mathcal{P}$, let $X_p(\omega,t)=U[p]X(\omega,t)$ and $R_p(s) = \mathbb{E}\left[X_p(\cdot,s+t)\overline{X_p(\cdot,t)}\right]$ be the autocorrelation function of $X_p$. By Theorem \ref{Bochner_thm}, there exists a bounded Borel measure $\mu_p$ such that
    \begin{equation*}
        R_p(s) = \int\limits_{\R^d}e^{2\pi i \xi\cdot s}\text{d}\mu_p(\xi) \text{ for all }s\in\R^d.
    \end{equation*}
    Similarly, define $R_{p,g_0}(s)=\mathbb{E}\left[X_p*g_0(\cdot,s+t)\overline{X_p*g_0(\cdot,t)}\right]$. Then, by Proposition \ref{weak_stat_conv} part (5), we have that
    \begin{equation*}
        R_{p,g_0}(s) = \int\limits_{\R^d}e^{2\pi i \xi\cdot s}|\widehat{g_0}(\xi)|^2\text{d}\mu_p(\xi) \text{ for all }s\in\R^d.
    \end{equation*}

    By Corollary \ref{cor_bound}, we know that 
    \begin{equation*}
        \E\left[|S[\mathcal{P}]X(\cdot,t)|^2\right]\leq \E\left[|X(\cdot,t)|^2\right]<\infty \text{, for all }t\in\R^d.
    \end{equation*}
    By definition, we have that
    \begin{equation*}
        \E\left[|S[\mathcal{P}]X(\cdot,t)|^2\right] =\sum_{p\in\mathcal{P}}\E\left[|U[p]X*g_0(\cdot,t)|^2\right]=\sum_{p\in\mathcal{P}}R_{p,g_0}(0)=\sum_{p\in\mathcal{P}}\int\limits_{\R^d}|\widehat{g_0}(\xi)|^2\text{d}\mu_p(\xi)
    \end{equation*}
    Define the set function $\widetilde{\mu}$ on $\mathcal{B}(\R^d)$ by $\widetilde{\mu}(A_d) = \sum\limits_{p\in\mathcal{P}}\mu_p(A_d)$ for $A_d\in\mathcal{B}(\R^d)$. Since the $\mu_p$ are all non-negative measures, it is easy to see that $\widetilde{\mu}$ is a measure and hence that $(\R^d,\mathcal{B}(\R^d),\widetilde{\mu})$ is a measure space. Moreover, since $\sum\limits_{p\in\mathcal{P}}\int\limits_{\R^d}|\widehat{g_0}(\xi)|^2\text{d}\mu_p(\xi) < \infty$ and the terms are non-negative, it is easily shown that
    \begin{equation}\label{norm_as_measure}
        \E\left[|S[\mathcal{P}]X(\cdot,t)|^2\right]=\int\limits_{\R^d}|\widehat{g_0}(\xi)|^2\text{d}\widetilde{\mu}(\xi) < \infty.
    \end{equation}

    Next, for fixed $p\in\mathcal{P}$ note that
    \begin{align*}
        &\hspace{0.1cm}\E\left[|X_p*g_0(\cdot,t)-X_p*g_0(\cdot,t+s)|^2\right] \\
        =&\hspace{0.1cm} \E\left[|X_p*g_0(\cdot,t)|^2\right] - 2\text{Re}\left(\E\left[X_p*g_0(\cdot,t+s)\overline{X_p*g_0(\cdot,t)}\right]\right) + \E\left[|X_p*g_0(\cdot,t+s)|^2\right]\\
        = &\hspace{0.1cm} 2R_{p,g_0}(0)-2\text{Re}\left(R_{p,g_0}(s)\right)
        = \int\limits_{\R^d}|\widehat{g_0}(\xi)|^2(2-2\cos(2\pi \xi\cdot s))\text{d}\mu_p(\xi)
    \end{align*}
    by Euler's formula. Summing over all $p\in\mathcal{P}$, we thus have that
    \begin{equation*}
        \E\left[|S[\mathcal{P}]X(\cdot,t)-S[\mathcal{P}]X(\cdot,t+s)|^2 \right] = \int\limits_{\R^d}|\widehat{g_0}(\xi)|^2(2-2\cos(2\pi\xi\cdot s))\text{d}\widetilde{\mu}(\xi),
    \end{equation*}
    which is well-defined because $2-2\cos(2\pi \xi \cdot s)$ is bounded and $|\widehat{g_0}|^2$ is integrable with respect to $\widetilde{\mu}$ by Equation \ref{norm_as_measure}. Clearly, $\lim\limits_{s\to0}2-2\cos(2\pi \xi \cdot s)=0$ for all $\xi\in \R^d$. Thus, by the Lebesgue dominated convergence theorem, we have that 
    \begin{equation*}
        \lim\limits_{s\to 0}\E\left[|S[\mathcal{P}]X(\cdot,t)-S[\mathcal{P}]X(\cdot,t+s)|^2 \right] = 0
    \end{equation*}
    for all $t\in\R^d$. This proves part (1).

    \textit{Proof of part (2)}. Let $R>0$ and $j\in\{1,\ldots,d\}$ be arbitrary, and let $s\in \R^d$ such that $s_i=0$ for $i\neq j$. Note that $2 - 2\cos(2\pi\xi \cdot s) = 4\sin^2(\pi\xi\cdot s)$ by a standard trigonometry identity. It is well known that, for all $-\frac{\pi}{2}\leq x\leq \frac{\pi}{2}$, we have $|\sin(x)|\geq \frac{|x|}{2}$. Thus, if $|\pi \xi\cdot c|\leq\frac{\pi}{2}$, we have that $4\sin^2(\pi\xi\cdot s) \geq |\pi \xi\cdot s|^2 = \pi^2 |\xi_js_j|^2$. 

    Let $\delta = \frac{1}{4R}$ so that, if $|s|=|s_j|< \delta$ and $\xi \in B_R(0)$, then $|\xi\cdot s| \leq |\xi||s| <\frac{1}{4}<\frac{1}{2}$. Hence, we see that 
    \begin{align*}&
        \E\left[|S[\mathcal{P}]X(\cdot,t)-S[\mathcal{P}]X(\cdot,t+s)|^2\right] = \int\limits_{\R^d}|\widehat{g_0}(\xi)|^24\sin^2(\pi\xi\cdot s)\text{d}\widetilde{\mu}(\xi)\\
        \geq &\int\limits_{B_R(0)}|\widehat{g_0}(\xi)|^24\sin^2(\pi\xi\cdot s)\text{d}\widetilde{\mu}(\xi)
        \geq \pi^2|s_j|^2 \int\limits_{B_R(0)}|\widehat{g_0}(\xi)|^2|\xi_j|^2\text{d}\widetilde{\mu}(\xi),
    \end{align*}
    where $\widetilde{\mu}$ is the measure defined above in the proof of part (1).

    Now, suppose that $\E\left[|S[\mathcal{P}]X(\cdot,t)-S[\mathcal{P}]X(\cdot,t+s)|^2 \right]$ is not identically $0$ in $s$. I claim that there must exist some $0<R_1<R_2<\infty$ such that 
    \begin{equation}\label{annulus_positive}
        \int\limits_{B_{R_2}(0)\setminus B_{R_1}(0)}|\widehat{g_0}(\xi)|^2\text{d}\widetilde{\mu}(\xi) > 0.
    \end{equation}
    Suppose not. Then, by sending $R_2\to \infty$ and $R_1\to 0$, we will have by the Lebesgue dominated convergence theorem that 
    \begin{equation*}
        \int\limits_{\R^d\setminus\{0\}}|\widehat{g_0}(\xi)|^2\text{d}\widetilde{\mu}(\xi) =0.
    \end{equation*}
    Since $|\widehat{g_0}|\geq 0$, we see that the measure $|\widehat{g_0}|^2\text{d}\widetilde{\mu}$ is only supported on the set $\{0\}$. This clearly implies that
    \begin{equation}\label{R_S problem}
        \int\limits_{\R^d}e^{2\pi i \xi\cdot s}|\widehat{g_0}(\xi)|^2\text{d}\widetilde{\mu}(\xi) =e^{2\pi i (0)\cdot s}|\widehat{g_0}(0)|^2\widetilde{\mu}(\{0\}) = |\widehat{g_0}(0)|^2\widetilde{\mu}(\{0\}),
    \end{equation}
    for all $s\in \R^d$. 

    Now, define the autocorrelation function $R_{S[\mathcal{P}]X}(s)$ of $S[\mathcal{P}]X$ by 
    \begin{align*}
        R_{S[\mathcal{P}]X}(s)\coloneq\sum_{p\in\mathcal{P}}R_{p,g_0}(s)=\int\limits_{\R^d}e^{2\pi i \xi\cdot s}|\widehat{g_0}(\xi)|^2\text{d}\widetilde{\mu}(\xi)=|\widehat{g_0}(0)|^2\widetilde{\mu}(\{0\}),
    \end{align*}
    for all $s\in \R^d$. Next, by expanding the terms, we see that
    \begin{align*}
        &\E\left[|S[\mathcal{P}]X(\cdot,t)-S[\mathcal{P}]X(\cdot,t+s)|^2 \right]
        = \sum_{p\in\mathcal{P}}\E\left[|X_p*g_0(\cdot,t)-X_p*g_0(\cdot,t+s)|^2\right]\\
        =&\sum_{p\in\mathcal{P}}2R_{p,g_0}(0)-2\text{Re}(R_{p,g_0}(s))
        =2R_{S[\mathcal{P}]X}(0)-2\text{Re}(R_{S[\mathcal{P}]X}(s)) \\
        =& 2|\widehat{g_0}(0)|^2\widetilde{\mu}(\{0\})-2|\widehat{g_0}(0)|^2\widetilde{\mu}(\{0\})=0,
    \end{align*}
    for all $s\in \R^d$, contradicting that $\E\left[|S[\mathcal{P}]X(\cdot,t)-S[\mathcal{P}]X(\cdot,t+s)|^2\right]$ is not identically $0$.

    So, there exists $0<R_1<R_2<\infty$ such that Inequality \ref{annulus_positive} holds. Let $H_i=\left(B_{R_2}(0)\setminus B_{R_1}(0)\right)\cap\left\{\xi\in\R^d:|\xi_i|\geq \frac{R_1}{\sqrt{d}} \right\}$, and note that $B_{R_2}(0)\setminus B_{R_1}(0)= \bigcup\limits_{i=1}^d H_i$. From Inequality 3.9, we thus have
    \[
    \sum_{i=1}^d\int\limits_{H_i}|\xi_i|^2|\widehat{g_0}(\xi)|^2\text{d}\Tilde{\mu}(\xi)\geq \frac{R_1}{\sqrt{d}}\int\limits_{B_{R_2}(0)\setminus B_{R_1}(0)}|\widehat{g_0}(\xi)|^2\text{d}\widetilde{\mu}(\xi) > 0.
    \]
    Hence, there exists $j$ such that the $j$-th term on the left hand side is strictly positive.

    Taking $R=R_2$, we must have that 
    \begin{equation*}
        \int\limits_{B_R(0)}|\xi_j|^2|\widehat{g_0}(\xi)|^2\text{d}\widetilde{\mu}(\xi) >0.
    \end{equation*}
    Thus, combining this with Equation \ref{decay_lower} tells us that there exists a constant $C>0$ such that, for all $s\in \R^d$ with $|s_j|<\frac{1}{4R}$ and $s_i=0$ for $i\neq j$, we have 
    \[
    \E\left[|S[\mathcal{P}]X(\cdot,t)-S[\mathcal{P}]X(\cdot,t+s)|^2\right] \geq C |s_j|^2.
    \]
    Thus, the left hand side can't converge to $0$ faster than quadratically in $|s|$. 

    \textit{Proof of part (3)}. Now, suppose that $g_0$ is bandlimited. As in the proof of part (1), we can write
    \begin{equation*}
        \E\left[|S[\mathcal{P}]X(\cdot,t)-S[\mathcal{P}]X(\cdot,t+s)|^2 \right] = \int\limits_{\R^d}|\widehat{g_0}(\xi)|^24\sin^2(\pi\xi\cdot s)\text{d}\widetilde{\mu}(\xi)
    \end{equation*}
    For all $x\in \R$, it is well known that $|\sin(x)|\leq |x|$. Hence, for all $\xi \in \text{supp}(\widehat{g_0})$, we have that $\sin^2(\pi \xi\cdot s)\leq \pi^2 |\xi\cdot s|^2\leq \pi^2 D^2 |s|^2$. Thus, we see that 
    \begin{equation*}
        \E\left[|S[\mathcal{P}]X(\cdot,t)-S[\mathcal{P}]X(\cdot,t+s)|^2 \right] \leq 4\pi^2 D^2|s|^2\int\limits_{\R^d} |\widehat{g_0}(\xi)|^2\text{d}\widetilde{\mu}(\xi)=4\pi^2 D^2|s|^2\E\left[|S[\mathcal{P}]X(\cdot,t)|^2\right]
    \end{equation*}
    Applying Corollary \ref{cor_bound}, we get Inequality \ref{decay_upper}.
\end{proof}

\begin{remark}

A similar bound, under the same conditions as in Theorem \ref{translation}, has recently been shown for general deterministic scattering transforms \cite{czaja2025translationinvariantbehaviorgeneralscattering}.
\end{remark}

\subsection{Stability under Small Random Time Changes}

Analogous to the deterministic case (see Theorem 2.12 from \cite{MallatOrig}, Theorem 3.6 part (d) from \cite{CzajaScat1}, and Theorem 2 from \cite{WiatowskiBIG}), we can prove stability of the stationary scattering transform under the actions of small (independent) random time changes. Suppose that $X:\Omega\times\R^d\rightarrow\C$ is a strictly stationary process and that $\tau:\Omega\times\R^d\to\R^d$ is a strictly stationary process, independent from $X$, such that $\tau$ is $P$-a.s. $C^1(\R^d)$ with $\|\grad\tau(\omega,\cdot)\|_{L^\infty(\R^d)}<1$. Additionally, assume that $\tau$ takes countably many values or that $X$ $P$-a.s. has continuous realizations. By Proposition \ref{tau_stationary_countable} (for the former case) or Proposition \ref{tau_stationary_continuous} (for the latter case), we have that $X_\tau(\omega,t) = X(\omega,t-\tau(\omega,t))$ is a mean square continuous, strictly stationary process.

The stability result below involves a bound depending on how bandlimited $X$ is (cf. the definition of $(\varepsilon,R)$-bandlimited functions in Section \ref{notation}).
\begin{definition}
Let $R>0$ and $\varepsilon\in [0,1)$. We say that a strictly stationary process $X$ is $(\varepsilon,R)$-bandlimited if the measure $\mu_X$ corresponding to the autocorrelation function $R_X$ satisfies 
\begin{equation}
(1-\varepsilon^2)\mu_X(\R^d)\leq \mu_X(Q_R(0)).
\label{epsilon_R_bandlimited}
\end{equation}
\end{definition}
\color{black}

There are three things to note. First, if $\varepsilon=0$, then Equation (\ref{epsilon_R_bandlimited}) says that $\mu_X$ is supported on $Q_R(0)$, analogous to $R$-bandlimited functions. Second, for fixed $\varepsilon>0$, for every mean square continuous strictly stationary process $X$ there exists $R>0$ sufficiently large such that Inequality (\ref{epsilon_R_bandlimited}) holds. Third, when comparing this definition to the definition of $(\varepsilon,R)$-bandlimited functions in Section 2.1, note that the latter inequality for such deterministic functions uses $\varepsilon$ instead of $\varepsilon^2$. However, since the measure $\mu_X$ here corresponds to the square of the $L^2(\Omega)$ norm of $X$ (instead of the unsquared norm as in the deterministic case), we use $\varepsilon^2$ in our definition.

With this, we are ready to prove the following stability result.
\begin{theorem}\label{STABILITY RESULT}
    Let $X:\Omega\times\R^d\to \C$ be a strictly stationary process which is mean square continuous and $(\varepsilon,R)$-bandlimited. Let $\tau:\Omega\times\R^d\to\R^d$ be a strictly stationary process, independent of $X$, such that $P$-a.s. $\tau$ is $C^1(\R^d)$ in time with $\|\grad\tau(\omega,\cdot)\|_{L^\infty(\R^d)}\leq \frac{1}{2d}$ $P$-a.s. and $\E[\|\tau(\omega,\cdot)\|_{L^\infty(\R^d)}^2]<\infty$. Further, suppose that $X$ and $\tau$ satisfy the conditions of Proposition \ref{tau_stationary_countable} or Proposition \ref{tau_stationary_continuous}, and let $X_\tau(\omega,t) \coloneq X(\omega,t-\tau(\omega,t))$. Then, there exists a constant $C>0$ (that does not depend on $X$ and $\tau$) such that for all $t\in\R^d$
    \begin{equation}
        \E\left[|S[\mathcal{P}]X(\cdot,t) - S[\mathcal{P}]X_\tau(\cdot,t) |^2 \right]\leq C\left(R^2\E\left[\|\tau(\omega,\cdot)\|_{L^\infty(\R^d)}^2\right] +\varepsilon^2 \right)\E\left[|X(\cdot,t)|^2\right].
    \end{equation}
\end{theorem}

\begin{proof}
    First, let's assume the conditions of Proposition \ref{tau_stationary_continuous}, i.e., that $P$-a.s. the realizations of $X$ are continuous. Let $\phi\in\mathcal{S}(\R^d)$  such that $\widehat{\phi}$ is real-valued and even, supported in $Q_2(0)$, is identically $1$ on $Q_1(0)$, and satisfies $0\leq \widehat{\phi}(\xi)\leq 1$ for all $\xi\in\R^d$. Define $\phi_R(t)\coloneq R^d\phi(Rt)$ and let $X_R(\omega,t) \coloneq X*\phi_R(\omega,t)$.  
    
    By Proposition \ref{tau_stationary_continuous}, $X$ and $X_\tau$ are mean-square continuous, jointly strictly stationary processes. Thus, by Theorem \ref{lip_thm} we have
    \[
    \E\left[|S[\mathcal{P}]X(\cdot,t)-S[\mathcal{P}]X_\tau(\cdot,t)|^2\right]\leq \E\left[|X(\cdot,t)-X_\tau(\cdot,t)|^2 \right].
    \]
    By the triangle inequality and the fact that $(a+b+c)^2\leq 4a^2+4b^2+4c^2$ for $a,b,c\in\R$, 
    \begin{align*}
       \E\left[|X(\cdot,t)-X_\tau(\cdot,t)|^2 \right]&\leq 4\Big(\E\left[|X(\cdot,t)-X_R(\cdot,t)|^2 \right] 
       \\ + &\E\left[|X_R(\cdot,t)-(X_R)_\tau(\cdot,t)|^2 \right] + \E\left[|(X_R)_\tau(\cdot,t) - X_\tau(\cdot,t)|^2\right]\Big). 
    \end{align*}
    where $(X_R)_\tau(\omega,t) = X_R(\omega,t-\tau(\omega,t))$.

    We shall bound the three terms separately. By assumption, since $\widehat{\phi}(0)=1$, $\int_{\R^d}\phi_R(x)\text dx=1$. Thus, 
    \[
    X(\omega,t) - X*\phi_R(\omega,t)= \int\limits_{\R^d}\left[X(\omega,t)-X(\omega,s)\right]\phi_R(t-s)\text ds.
    \]
    Thus,
    \begin{align*}
        &\hspace{0.1cm}\E\left[|X(\cdot,t)-X_R(\cdot,t)|^2\right]\\
        =&\hspace{0.1cm}\E\left[\left(\int [X(\cdot,t)-X(\cdot,s) \phi_R(t-s)\text{d}s\right)\overline{\left(\int [X(\cdot,t)-X(\cdot,s') \phi_R(t-s')\text{d}s'\right)}\right]\\
        = & \hspace{0.1cm} \E\left[\iint[X(\cdot,t)-X(\cdot,s)][\overline{X(\cdot,t)-X(\cdot,s')}]\phi_R(t-s)\overline{\phi_R(t-s')}\text d s\text d s'\right].
    \end{align*}
    By the Fubini-Tonelli Theorem, this is equal to
    \begin{align*}
        &\iint\E\left[[X(\cdot,t)-X(\cdot,s)][\overline{X(\cdot,t)-X(\cdot,s')}]\phi_R(t-s)\overline{\phi_R(t-s')}\right]\text d s\text d s'\\
        =& \iint\left(R_X(0)-R_X(t-s')-R_X(s-t)+R_X(s-s')\right)\phi_R(t-s)\overline{\phi_R(t-s')}\text ds\text ds',
    \end{align*}
    where $R_X(s) = \E\left[X(\cdot,s+r)\overline{X(\cdot,r)}\right] =\int e^{2\pi i \xi\cdot s}\text{d}\mu_X(\xi)$. Notice that 
    \[
    \int R_X(s)\phi_R(s)\text d s = \iint e^{2\pi i \xi\cdot s}\text{d}\mu_X(\xi)\phi_R(s)\text{d}s = \int \widehat{\phi_R}(\xi)\text d\mu_X(\xi),
    \]
    since $\widehat{\phi_R}$ is even. Since we assumed $\widehat{\phi_R}$ is real-valued and even, we have that $\phi_R$ is real-valued and even. Thus, we have
    \[
    \int R_X(t-s')\overline{\phi_R(t-s')}\text{d}s'=\int R_X(s-t)\phi_R(t-s)\text{d}s=\int \widehat{\phi_R}(\xi)\text{d}\mu_X(\xi).
    \]
    Finally, notice that
    \begin{align*}
        &\iint R_X(s-s')\phi_R(t-s)\overline{\phi_R(t-s')}\text{d}s\text{d}s'
        = \iint R_X(s'-s)\phi_R(s)\phi_R(s')\text{d}s\text{d}s'\\
        = &\iiint e^{2\pi i\xi\cdot(s'-s)}\phi_R(s)\phi_R(s')\text{d}\mu_X(\xi)\text{d}s\text{d}s' 
        = \int \left(\widehat{\phi_R}(\xi)\right)^2\text{d}\mu_X(\xi)
    \end{align*}
    since $\widehat{\phi_R}$ is even and real-valued. Since $\int_{\R^d}\phi_R(x)\text{d}x = 1$, we thus get
    \begin{align}\label{term1_part1}
        \E\left[|X(\cdot,t)-X_R(\cdot,t)|^2\right]=
        \int\left|1-\widehat{\phi_R}(\xi)\right|^2\text{d}\mu_X(\xi).
    \end{align}
    Since $\widehat{\phi_R}\equiv 1$ on $Q_R(0)$ and since $|1-\widehat{\phi_R}(\xi)|\leq 1$ for all $\xi\in\R^d$, this is bounded above by
    \begin{align}\label{term1_part2}
        \int_{\R^d\setminus Q_R(0)}\text{d}\mu_X(\xi)=\mu_X(\R^d\setminus Q_R(0))\leq \varepsilon^2\mu_X(\R^d)=\varepsilon^2\E\left[|X(\cdot,t)|^2\right].
    \end{align}
    This takes care of the first term.

    For the third term, by Proposition \ref{stat_conv} part (2), $X$ and $X_R$ are jointly strictly stationary. Thus, $X-X_R$ is strictly stationary; also, since $\phi_R$ is Schwartz, we have by Proposition \ref{stat_conv} part (3) that $X_R$ $P$-a.s. has continuous realizations. Since this is also true for $X$, we see that $X-X_R$ $P$-a.s. has continuous realizations. So, by Proposition \ref{tau_stationary_continuous} part (3) we have
    \[
    \E\left[|(X_R)_\tau(\cdot,t)-X_\tau(\cdot,t)|^2\right]=\E\left[|(X_R-X)_\tau(\cdot,t)|^2\right] = \E\left[|X_R(\cdot,t)-X(\cdot,t)|^2\right], 
    \]
    where $(X_R)_\tau(\omega,t) = X_R(\omega,t-\tau(\omega,t))$. By Equations (\ref{term1_part1}) and (\ref{term1_part2}), we thus get
    \[
    \E\left[|(X_R)_\tau(\cdot,t)-X_\tau(\cdot,t)|^2\right]\leq \varepsilon^2\E\left[|X(\cdot,t)|^2\right].
    \]
    This takes care of the third term.

    For the second term, notice that 
    \[
    (X_R)_\tau(\omega,t)-X_R (\omega,t)= \int_{\R^d}X(\omega,s)(\phi_R(t-\tau(\omega,t)-s)-\phi_R(t-s))\text{d} s.
    \]
    Thus, $(X_R)_\tau(\omega,t)-X_R(\omega,t) = K_\tau(\omega) X(\omega,t)$ where $K_\tau(\omega)$ is an integral operator with random kernel $k_\tau(\omega,t,s) = \phi_R(t-\tau(\omega,t)-s)-\phi_R(t-s)$, independent of X. We shall show that there exists a function $\widetilde{k}_\tau:\R^d\times \R^d\to \C$ such that
    \begin{equation}
        \E\left[k_{\tau}(\cdot,t,s)\overline{k_{\tau}(\cdot,t,s')}\right] = \widetilde{k}_\tau(t-s,t-s'),
        \label{exp_time}
    \end{equation}
and
    \begin{equation}
        \iint |\widetilde{k}_\tau(v,v')| |v-v'|\text{d}v\text{d}v' < \infty.
        \label{exp_fin}
    \end{equation}
    Then, by Lemma 4.8 from \cite{MallatOrig}, we have that
    \[
    \E\left[|K_\tau(\cdot) X(\cdot,t)|^2 \right]\leq \E\left[\|K_\tau(\cdot)\|^2\right]\E\left[|X(\cdot)|^2\right],
    \] 
    where $\|K_\tau(\cdot)\|$ is the operator norm of a realization of $K_\tau(\omega)$. To prove Equation \ref{exp_time}, note that 
    \begin{align*}
        k_\tau(\omega,t,s)&\overline{k_\tau(\omega,t,s')} = \phi_R(t-s)\overline{\phi_R(t-s')} - \phi_R(t-\tau(\omega,t)-s)\overline{\phi_R(t-s')} \\
        -& \phi_R(t-s)\overline{\phi_R(t-\tau(\omega,t)-s'}) + \phi_R(t-\tau(\omega,t)-s)\overline{\phi_R(t-\tau(\omega,t)-s')}.
    \end{align*}
    We take the expectation of each term in this sum. Clearly, $\E\left[\phi_R(t-s)\overline{\phi_R(t-s')}\right]=\phi_R(t-s)\overline{\phi_R(t-s')}$ only depends on $t-s$ and $t-s'$. For the second term, we use the strict stationarity of $\tau$ to see that
    \begin{align*}
    \E\left[\phi_R(t-\tau(\cdot,t)-s)\overline{\phi_R(t-s')}\right] =& \hspace{0.1cm}\overline{\phi_R(t-s')}\E\left[\phi_R(t-\tau(\cdot,t)-s)\right]\\
    = & \hspace{0.1cm}\overline{\phi_R(t-s')}\E\left[\phi_R(t-s-\tau(\cdot,t-s))\right].
    \end{align*}
    Thus, this term only depends on $\tau$, $t-s$, and $t-s'$; similarly,
    \[
    \E\left[\phi_R(t-s)\overline{\phi_R(t-\tau(\cdot,t)-s'})\right]=\phi_R(t-s)\E\left[\overline{\phi_R(t-s'-\tau(\cdot,t-s'))}\right].
    \]

    For the last term, notice that $s-s' = (t-s') - (t-s)$. Hence, once again using strict stationarity, we get
    \begin{align*}
        &\hspace{0.1cm}\E\left[\phi_R(t-\tau(\cdot,t)-s)\overline{\phi_R(t-\tau(\cdot,t)-s')}\right]\\ =&\hspace{0.1cm} \E\left[\phi_R(t-\tau(\cdot,s-s')-s)\overline{\phi_R(t-\tau(\cdot,s-s')-s')}\right].
    \end{align*}
    Adding up the terms, we see that $\E\left[k_\tau(\cdot,t,s)\overline{k_\tau(\cdot,t,s')}\right]$ only depends on $\tau$, $t-s$, and $t-s'$, proving \eqref{exp_time}.

    By the Fubini-Tonelli Theorem 
    \begin{align*}
        &\iint |\widetilde{k}(v,v')| |v-v'|\text{d}v\text{d}v'\\\leq & \iint\E\left[\left|k_\tau(\cdot,0,-v)\overline{k_\tau(\cdot,0,-v')}\right|\right]|v-v'|\text{d}v\text{d}v'\\
        = & \hspace{0.1cm}\E\left(\iint |k_\tau(\cdot,0,-v)k_\tau(\cdot,0,-v')||v-v'|\text{d}v\text{d}v'\right)\\
        \leq &\hspace{0.1cm}\E\left(\iint |\phi_R(v)\phi_R(v')||v-v'|\text{d}v\text{d}v'\right) \\
         &+  \E\left(\iint |\phi_R(v-\tau(\cdot,0))\phi_R(v')||v-v'|\text{d}v\text{d}v' \right)\\
        & + \E\left(\iint |\phi_R(v)\phi_R(v'-\tau(\cdot,0))||v-v'|\text{d}v\text{d}v' \right)\\
        & + \E\left(\iint |\phi_R(v-\tau(\cdot,0))\phi_R(v'-\tau(\cdot,0))||v-v'|\text{d}v\text{d}v' \right).
    \end{align*}
    We shall show that each of these terms is finite. Since $\phi_R\in \mathcal{S}(\R^d)$, it is clear that the first term is finite. For the last term, after the change of variables $v\mapsto v+\tau(\omega,0)$ and $v'\mapsto v'+\tau(\omega,0)$, note that
    \begin{align*}
    \iint |\phi_R(v-\tau(\omega,0))\phi_R(v'-\tau(\omega,0))||v-v'|\text{d}v\text{d}v'
    = \iint|\phi_R(v)\phi_R(v')||v-v'| \text{d}v\text{d}v'
    \end{align*}
    is finite and independent of $\omega$. Taking expectation, the last term is also finite. For the second term, notice that, by a change of variables,
    \begin{align*}
        \iint |\phi_R(v-\tau(\omega,0))\phi_R(v')||v-v'|\text{d}v\text{d}v'
        =\iint|\phi_R(v)\phi_R(v')||v+\tau(\omega,0)-v'|\text{d}v\text{d}v'.
    \end{align*}
    
    Since $|\tau(\omega,0)|\leq \|\tau(\omega,\cdot)\|_{L^\infty(\R^d)}$ and $\E\left[\|\tau(\omega,\cdot)\|_{L^\infty(\R^d)}\right]\leq\left(\E\left[\|\tau(\omega,\cdot)\|_{L^\infty(\R^d)}^2\right]\right)^{1/2}<\infty$ by Jensen's inequality, it's easily seen that the expectation of this integral is finite. Thus, the second term is finite, and similarly so is the third term. Combining, these results prove \eqref{exp_fin}. Hence, $\E\left[|K_\tau(\cdot) X(\cdot,t)|^2 \right]\leq \E\left[\|K_\tau(\cdot)\|^2\right]\E\left[|X(\cdot,t)|^2\right]$.

    It remains to bound $\E\left[\|K_\tau(\cdot)\|^2\right]$. Since we assumed that $\tau(\omega,\cdot)$ is $P$-a.s. $C^1(\R^d)$, by the proof of Theorem 3.6(d) from \cite{CzajaScat1},
    \[
    \|K_{\tau}(\cdot)\|^2\leq 4R^2\|\grad\phi\|_{L^1}^2\|\tau(\omega,\cdot)\|_{L^\infty(\R^d)}^2 \textrm{ $P$-a.s.}
    \]
    Thus, 
    \[
    \E\left[\|K_{\tau}(\cdot)\|^2\right]\leq 4R^2\|\grad\phi\|_{L^1}^2\E\left[\|\tau(\omega,\cdot)\|_{L^\infty(\R^d)}^2\right].
    \]
    Taking $C = 4\max\{2,4\|\grad\phi\|_{L^1}^2\}$ completes the proof. 

    Now, suppose the assumptions of Proposition \ref{tau_stationary_countable}, i.e., that $\tau$ takes at most countably many values. We still have that $X$ and $X_R$ are jointly strictly stationary by Proposition \ref{stat_conv} part (2), and so $(X_R)_\tau$, $X_\tau$ are jointly strictly stationary by Proposition $\ref{tau_stationary_countable}$. Thus, by the same Proposition, we have that
    \begin{equation*}
        \E\left[|(X_R)_\tau(\cdot,t)-X_\tau(\cdot,t)|^2\right]\leq \E\left[|X_R(\cdot,t)-X(\cdot,t)|^2\right]\leq \varepsilon^2\E\left[|X(\cdot,t)|^2\right]. 
    \end{equation*}
    The rest of the proof remains the same.
\end{proof}

We have proved here several general properties of stationary scattering transforms, but there are many other properties one might desire. For example, in applications, one can only hope to consider the scattering transform over paths $p\in \Lambda^k$ where $k\leq K$ for some fixed $K$. Thus, one would want the outputs calculated from higher-order paths to be negligible so that their absence won't seriously impact the application of the stationary scattering transform. While such a property has been proven to hold for some collections of filters in the deterministic setting \cite{CzajaScat1,W/G/BDecay}, it does not hold in general \cite{Fuhr}. In the next section, we detail one particular kind of stationary scattering transforms that exhibits such negligibility of higher-order outputs.

\section{Energy Decay for Stationary Fourier Scattering Transforms}

In this section, we focus on a special case of the stationary scattering transform called the \textit{stationary Fourier scattering transform}, following inspiration from similar scattering transforms defined for the deterministic setting \cite{CzajaScat1,CzajaScat2}. We shall prove that the energy over paths $p\in\Lambda_F^k$ of the stationary Fourier scattering transform decays exponentially fast in $k$, and hence that higher-order terms are negligible. 

\subsection{Definitions and Setup}

First, we define a uniform covering frame, see \cite{CzajaScat1}.

\begin{definition}\label{UCF}
	Suppose we have a semi-discrete Bessel sequence (see Definition \ref{Bessel})
	\[
	\mathcal{G}_F=\{g_0\}\cup\{g_\lambda\colon \lambda\in\Lambda_F\},
	\]
	for some indexing set $\Lambda_F$ with $0\not\in\Lambda_F$. $\mathcal{G}_F$ is said to be a uniform covering frame if it satisfies the following assumptions. 
	\begin{enumerate}
		\item
		\emph{Assumptions on $g_0$ and $g_\lambda$}. Let $g_0\in L^1(\R^d)\cap L^2(\R^d)$ be such that $\widehat{g_0}$ is supported in a neighborhood of the origin and $|\widehat{g_0}(0)|=1$. For each $\lambda\in\Lambda_F$, let $g_\lambda\in L^1(\R^d)\cap L^2(\R^d)$ be such that $\supp(\widehat{g_\lambda})$ is compact and connected. 
		\item
		\emph{Uniform covering property}. For any $R>0$, there exists an integer $N>0$ such that for each $\lambda \in \Lambda_F$, the set $\supp(\widehat{g_\lambda})$ can be covered by $N$ cubes of side length $2R$.
        
        %There exists an $R$ such that, for each $ \lambda$, there exists $ \xi_\lambda\in\R^d$ such that $\supp(\widehat{g_\lambda})\subseteq B_R(\xi_\lambda)$.
		\item
		\emph{Frame condition}. Assume that, for all $\xi\in\R^d$,
		\begin{equation}
		\label{eq frame} 
		|\widehat{g_0}(\xi)|^2+\sum_{\lambda\in\Lambda_F} |\widehat{g_\lambda}(\xi)|^2=1.
		\end{equation}
	\end{enumerate}
    \end{definition}
\begin{remark}
    The uniform covering property is equivalent to saying that the supports of $\widehat{g_{\lambda}}$ are each contained in some ball of fixed radius $R>0$, where $R$ is independent of $\lambda$. 
\end{remark}

With this, we can define the stationary Fourier scattering transform.
\begin{definition}
    A stationary Fourier scattering transform $S[\mathcal{P}_F]$ of a mean square continuous, strictly stationary process $X$ is defined to be a stationary scattering transform (see Definition \ref{stat_scat_def}) of $X$ whose semi-discrete Bessel sequence $\mathcal{G}_F$ is a uniform covering frame. Here, $\mathcal{P}_F=\bigcup\limits_{k=0}^\infty\Lambda_F^k$.
\end{definition}

As a stationary Fourier scattering transform is by definition a stationary scattering transform, it inherits all of the properties proved above (namely, the properties of Theorems \ref{lip_thm}, \ref{translation}, and \ref{STABILITY RESULT}, and Corollary \ref{cor_bound}). Additionally, we shall show that, for all mean square continuous, strictly stationary processes $X$, the energy over paths of length $p\in\Lambda_F^k$ for fixed $k$ of the stationary Fourier scattering propagator, i.e.,
\[
\sum_{p\in\Lambda_F^k}\E\left[|U_F[p]X(\cdot,t)|^2\right]
\]
decays exponentially fast in $k$ (see Theorem \ref{norm_decay}). As a consequence, we shall also show that the stationary Fourier scattering transform preserves energy, i.e.,
\[
\E\left[|X(\cdot,t)|^2\right] = \E\left[|S[\mathcal{P}_F]X(\cdot,t)|^2\right] \text{, for all }t\in \R^d.
\]
These results are in line with the deterministic Fourier scattering transform \cite{CzajaScat1}.

In order to prove the results on energy decay and preservation, we need the following result, cf. Proposition 3.1 in \cite{CzajaScat1}.

\begin{lemma}\label{}
    Let $X$ be a strictly stationary process which is mean square continuous. Then, for a stationary Fourier scattering transform $S[\mathcal{P}_F]$ with uniform covering frame $\mathcal{G}_F$ and for every $k\in \N$, 
    \begin{equation}\label{frame_condition}
        \sum_{p\in\Lambda_F^k}\E\left[|U_F[p]X*g_0(\cdot,t)|^2\right]+\sum_{p'\in\Lambda_F^{k+1}}\E\left[|U_F[p']X(\cdot,t)|^2\right]=\sum_{p\in\Lambda_F^k}\E\left[|U_F[p]X(\cdot,t)|^2\right],
    \end{equation}
    for all $t\in\R^d$. Also, for every $K\in \N$
    \begin{equation}\label{telescope}
        \sum_{p\in \Lambda_F^{K+1}}\E\left[|U_F[p]X(\cdot,t)|^2\right] + \sum_{k=0}^K\sum_{p\in\Lambda_F^k}\E\left[|U_F[p]X*g_0(\cdot,t)|^2\right] = \E\left[|X(\cdot,t)|^2\right],
    \end{equation}
    for all $t\in\R^d$.
\end{lemma}
\begin{proof}
    For each path $p\in\Lambda_F^k$, let $\mu_p$ be the bounded Borel measure such that $\E\left[|U_F[p]X|^2(\cdot,t)\right]=\int_{\R^d}1d\mu_p$. By the frame condition and Proposition \ref{weak_stat_conv} part (5), notice that 
    \begin{align*}
        &\E\left[|U_F[p]X*g_0(\cdot,t)|^2\right]+\sum_{\lambda\in \Lambda_F}\E\left[|U_F[(p,\lambda)]X(\cdot,t)|^2\right]\\ =& \int_{\R^d}|\widehat{g_0}|^2+\sum_{\lambda\in\Lambda_F}|\widehat{g_\lambda}|^2\text{d}\mu_p
        =\int_{\R^d}1\text d\mu_p
        = \hspace{0.1cm}\E\left[|U_F[p]X(\cdot,t)|^2\right].
    \end{align*}
    Summing over $p\in\Lambda_F^k$ and noting that every $p'\in\Lambda_F^{k+1}$ can be written as $p'=(p,\lambda)$ for $\lambda\in\Lambda_F$, we see for all $t\in\R^d$ that
    \[
    \sum_{p\in\Lambda_F^k}\E\left[|U_F[p]X*g_0(\cdot,t)|^2\right]+\sum_{p'\in\Lambda_F^{k+1}}\E\left[|U_F[p']X(\cdot,t)|^2\right]=\sum_{p\in\Lambda_F^k}\E\left[|U_F[p]X(\cdot,t)|^2\right],
    \]
    which proves Equation (\ref{frame_condition}). Summing both sides from $k=0$ to $K$, using $\Lambda_F^0 = \varnothing$ with $U_F[\varnothing]X=X$, and subtracting $\sum\limits_{k=1}^K\E\left[|U_F[p]X(\cdot,t)|^2\right]$ from both sides, we get Equation (\ref{telescope}). 
\end{proof}

\subsection{Energy Decay Proof}

Now, we shall show that the energy over paths $p\in\Lambda_F^k$ of the stationary Fourier scattering transform decays exponentially in $k$ (see Theorem \ref{norm_decay}, cf. Proposition 3.3 in \cite{CzajaScat1}). As a consequence, we shall see that the stationary Fourier scattering transform is energy preserving (see Corollary \ref{energy_preserving}).

\begin{theorem}
    Let $S[\mathcal{P}_F]$ be a stationary Fourier scattering transform with corresponding uniform covering frame $\mathcal{G}_F$ and stationary scattering propagator $U$. There exists a constant $C_0 \in (0,1)$ (depending only on the uniform covering frame) such that for every strictly stationary process $X$ which is mean square continuous and every integer $K\geq 1$,
    \[
    C_0^{K-1}\E\left[|X*g_0(\cdot,t)|^2\right] + \sum_{p\in \Lambda_F^k}\E[|U_F[p]X(\cdot,t)|^2] \leq C_0^{K-1} \E\left[|X(\cdot,t)|^2\right] \text{, for all $t\in \R^d$}.
    \]
    \label{norm_decay}
\end{theorem}

\begin{proof}
    We begin by following a similar argument in the proof of Proposition 3.3 in \cite{CzajaScat1}, and note that there exists $\varphi \in L^1\cap L^2(\R^d)$ such that $\varphi\geq 0$, $\widehat\varphi$ is continuous and is decreasing along each Euclidean coordinate, $|\widehat \varphi(0)|>0$, and $|\widehat\varphi(\xi)| \leq |\widehat {g_0}(\xi)|$ for all $\xi\in\R^d$. There exists $R = R_\varphi>0$ and $C=C_\varphi \in (0,1)$ such that $|\widehat{\varphi}(\xi)|^2\geq C$ for all $\xi \in Q_R(0)$. By the uniform covering property, there exists $N=N_R $ such that for for all $\lambda \in \Lambda_F$, there exists $\{\xi_{\lambda,n}:n=1,\ldots,N\}\subseteq \R^d$ such that 
    \[
    \supp (\widehat{g_\lambda}(\xi))\subseteq \bigcup_{n=1}^N Q_R(\xi_{\lambda,n}).
    \]

    Let $1\leq k \leq K$ and fix $q\in \Lambda_F^{k-1}$. From the setup and Proposition \ref{weak_stat_conv} part (5), we see that there exists a bounded Borel measure $\mu_q$ such that
    \[
    \E\left[|U_F[q]X*g_\lambda(\cdot,t)|^2\right] = \int_{\R^d}|\widehat{g_\lambda}(\xi)|^2\text d \mu_q(\xi)
    \]
    where the right-hand side is independent of $t$ by stationarity. Applying the uniform covering property above and the fact that $C\leq |\widehat{\varphi}(\xi-\xi_{\lambda,n})|$ for $\xi\in Q_R(\xi_{\lambda,n})$, we see that 
    \begin{align*}
        \int_{\R^d}|\widehat{g_\lambda}(\xi)|^2\text d \mu_q(\xi)&\leq \sum_{n=1}^N \int_{Q_R(\xi_{\lambda,n})}|\widehat{g_\lambda}(\xi)|^2\text d \mu_q(\xi)\\
        &\leq \frac{1}{C}\sum_{n=1}^N \int_{Q_R(\xi_{\lambda,n})}|\widehat{g_\lambda}(\xi)\widehat{\varphi}(\xi-\xi_{\lambda,n}) |^2\text d \mu_q(\xi)\\
        &\leq \frac{1}{C}\sum_{n=1}^N \int_{\R^d}|\widehat{g_\lambda}(\xi)\widehat{\varphi}(\xi-\xi_{\lambda,n}) |^2\text d \mu_q(\xi)\\
        &= {1\over C}\sum_{n=1}^N\E\left[|U_F[q]X*g_\lambda*M_{\xi_{\lambda,n}}\varphi(\cdot,t)|^2 \right].
    \end{align*}
    For each $t\in\R^d$, it is clear that $|U_F[q]X*g_\lambda*M_{\xi_{\lambda,n}}\varphi(\omega,t)|\leq |U_F[q]X*g_\lambda|*|M_{\xi_{\lambda,n}}\varphi|(\omega,t) = |U_F[q]X*g_\lambda|*\varphi(\omega,t)$ $P$-a.s. since $\varphi$ is real-valued and non-negative. Hence,
    \begin{align*}
        {1\over C}\sum_{n=1}^N\E\left[|U_F[q]X*g_\lambda*M_{\xi_{\lambda,n}}\varphi(\cdot,t)|^2 \right]&\leq\color{black}{1\over C}\sum_{n=1}^N\E\left[ \big||U_F[q]X*g_\lambda|*\varphi(\cdot,t) \big|^2\right]\\ &={N\over C}\E\left[ |U_F[(q,\lambda)]X*\varphi(\cdot,t) |^2\right].
    \end{align*}
    The last equality holds since the interior of the sum on the right-hand side of the inequality is independent of $N$ and $U_F[q]X*g_\lambda = U_F[(q,\lambda)]X$. Note that  
    \begin{align*}
        &\E\left[ |U_F[(q,\lambda)]X*\phi (\cdot,t)|^2\right] =\int_{\R^d}|\widehat{\varphi}(\xi)|^2 \text d\mu_{(q,\lambda)}(\xi)\\
        \leq &\int_{\R^d}|\widehat{g_0}(\xi)|^2 \text d\mu_{(q,\lambda)}(\xi)
        = \hspace{0.1cm} \E\left[ |U_F[(q,\lambda)]X*g_0 (\cdot,t)|^2\right].
    \end{align*}
    Thus, we have that 
    \begin{equation*}
    \E\left[ |U_F[q]X*g_\lambda (\cdot,t)|^2\right]\leq {N\over C}\E\left[ ||U_F[q]X*g_\lambda|*g_0 (\cdot,t)|^2\right].
    \end{equation*}
    Note that $N,C$ are independent of $q\in \Lambda_F^{k-1}$ and $\lambda\in\Lambda_F$. Thus, summing over $\lambda,q$, and noting that every path $p \in \Lambda_F^k$ can be written as $p = (q,\lambda)$, we get that 
    \begin{equation*}
        {C\over N}\sum_{p\in \Lambda_F^k}\E\left[ |U_F[p]X(\cdot,t)|^2\right]\leq \sum_{p\in\Lambda_F^k}\E\left[ ||U_F[p]X|*g_0 (\cdot,t)|^2\right].
    \end{equation*}
    Let $C_0 = 1 - {C\over N}$. Applying Equation (\ref{frame_condition}) to the right-hand side and rearranging, we get that
    \begin{equation*}
        \sum_{p\in \Lambda_F^{k+1}}\E\left[ |U_F[p]X(\cdot,t)|^2\right]\leq C_0\sum_{p\in\Lambda_F^k}\E\left[ |U_F[p]X(\cdot,t)|^2\right].
    \end{equation*}
    Iterating this inequality, and applying Equation (\ref{frame_condition}) with $k=0$, we see that
    \begin{align*}
        \sum_{p\in \Lambda_F^{K}}\E\left[ |U_F[p]X(\cdot,t)|^2\right]\leq& \hspace{0.1cm}C_0^{K-1}\sum_{p\in \Lambda_F}\E\left[ |U_F[p]X(\cdot,t)|^2\right] \\
        =& \hspace{0.1cm}C_0^{K-1}\left(\E\left[|X(\cdot,t)|^2\right]-\E\left[|X*g_0(\cdot,t)|^2\right] \right)
    \end{align*}
\end{proof}

From this result, we can immediately show that the stationary Fourier scattering transform is energy preserving. 
\begin{corollary}\label{energy_preserving}
    Let $S$ be a stationary Fourier scattering transform, and let $X$ be a strictly stationary process which is mean square continuous. Then,
    \begin{equation}
        \E\left[|X(\cdot,t)|^2\right] = \E\left[|S[\mathcal{P}_F]X(\cdot,t)|^2\right] \text{, for all }t\in\R^d.
    \end{equation}
\end{corollary}
\begin{proof}
    By Equation \ref{telescope}, we know that for all $K\in\N$
    \begin{equation}
        \sum_{p\in \Lambda_F^{K+1}}\E\left[|U_F[p]X(\cdot,t)|^2\right] + \sum_{k=0}^K\sum_{p\in\Lambda_F^k}\E\left[|U_F[p]X*g_0(\cdot,t)|^2\right] = \E\left[|X(\cdot,t)|^2\right].
    \end{equation}
    Thus,
    \begin{align*}
        &\E\left[|S[\mathcal{P}_F]X(\cdot,t)|^2\right]=\lim\limits_{K\to\infty}\sum_{k=0}^K\sum_{p\in\Lambda_F^k}\E\left[|U_F[p]X*g_0(\cdot,t)|^2\right]\\
        = \hspace{0.1cm}\E&\left[|X(\cdot,t)|^2\right] - \lim\limits_{K\to\infty}\sum_{p\in \Lambda_F^{K+1}}\E\left[|U_F[p]X(\cdot,t)|^2\right]
        = \hspace{0.1cm}\E\left[|X(\cdot,t)|^2\right],
    \end{align*}
    since $\lim\limits_{K\to\infty}\sum\limits_{p\in \Lambda_F^{K+1}}\E\left[|U_F[p]X(\cdot,t)|^2\right]=0$ by Theorem \ref{norm_decay}.
\end{proof}

\subsection{Comparing Wavelet and Fourier Scattering Features}

\begin{figure}[htp]
    \centering
    \begin{subfigure}[htp]{\linewidth}
        \centering
        \includegraphics[width=0.5\linewidth]{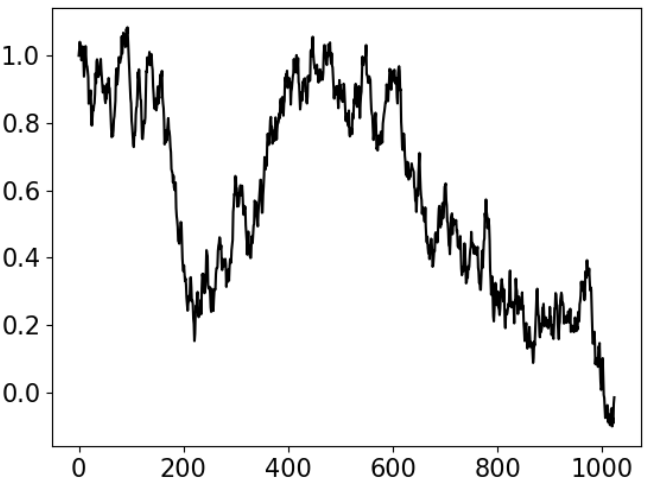}
        \caption{Instance of an Ornstein-Uhlenbeck process.}
        \label{OU_instance1}
    \end{subfigure}
    \begin{subfigure}[htp]{0.48\linewidth}
        
        \includegraphics[width=1\linewidth]{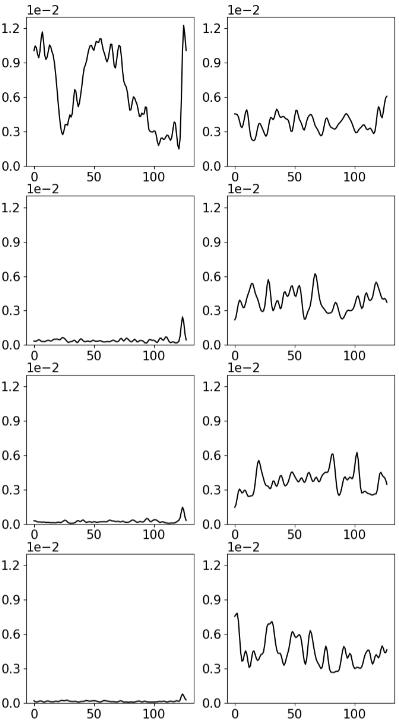}
        \caption{First 4 layer 1 scattering outputs (Fourier on the left, wavelet on the right)}
        \label{layer1_1}
    \end{subfigure}\hfill
    \begin{subfigure}[htp]{0.48\linewidth}
        \includegraphics[width=1\linewidth]{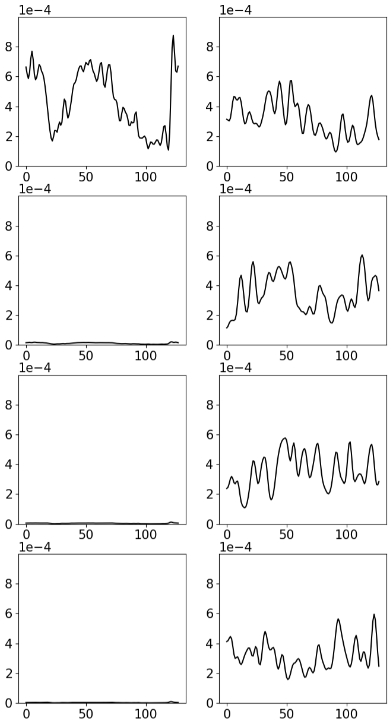}
        \caption{First 4 layer 2 scattering outputs (Fourier on the left, wavelet on the right)}
        \label{layer2_1}
    \end{subfigure}
    \caption{A comparison of scattering transform features of a strictly stationary process. In subfigure \ref{OU_instance1}, we have an instance of an Ornstein-Uhlenbeck process. In subfigures \ref{layer1_1} and \ref{layer2_1}, we have 4 first and second layer Fourier and wavelet scattering outputs of the instance.}
    \label{opt1}
\end{figure}

We close this paper with a case study to test the suitability of the proposed stationary scattering transform. Our definition enables us to use different features constructions that can be adapted to specific processes. In Figure \ref{opt1}, we provide a visual comparison of the features that can be extracted by different scattering transforms. The top image is an instance of an Ornstein-Uhlenbeck process (see \cite{Koralov_Sinai} for the definition). The bottom images display the outputs of the first (i.e., one filter is applied) and second (i.e., two filters) layers of the Fourier and wavelet scattering transforms. The scattering transform was calculated using the package Kymatio \cite{kymatio}, with 3 scales and 6 wavelets per octave \cite{Anden_Mallat3}. The Fourier scattering transform was calculated using code from \url{https://github.com/weilinlimath/1D-Fourier-Scattering-Transform}, with a window size of $32$, frequency density of $0.5$, and circular convolution.

\appendix

\nopunct\section{}

Here, we provide proofs of Propositions \ref{stat_conv}, \ref{tau_stationary_countable}, and \ref{tau_stationary_continuous}, which detail how convolutions and actions of small diffeomorphisms preserve strict stationarity. 

\textbf{Proof of Proposition \ref{stat_conv}.}
First, we prove part (1), i.e., that $X*g$ is strictly stationary. Let $g_m:\R^d\to \C$ be continuous and compactly supported functions such that $\lim\limits_{m\to\infty}\|g-g_m\|_{L^1}=0$. By a similar argument as the proof of Proposition \ref{weak_stat_conv} part (3), it can be shown that
\begin{equation*}
    \E\left[|X*g(\cdot,t)-X*g_m(\cdot,t)|^2\right]\leq \E\left[|X(\cdot,t)|^2\right]\|g-g_m\|_{L^1}^2\to 0
\end{equation*}
uniformly in $t\in\R^d$ as $m\to\infty$. Thus, $X*g_m(\cdot,t)$ converges in $L^2(\Omega)$ to $X_g(\cdot,t)$ for all $t\in \R^d$.

Assume for now that $X*g_m$ is strictly stationary for each $m$, which we shall prove below. For fixed $t_1,\ldots,t_k\in\R^d$, we have from above that $(X*g_m(\cdot,t_1),\ldots,X*g_m(\cdot,t_k))$ converges in $L^2(\Omega)$ to $(X*g(\cdot,t_1),\ldots,X*g(\cdot,t_k))$, and hence in distribution. But, we also have by strict stationary that, for any $s\in \R^d$, $(X*g_m(\cdot,t_1),\ldots,X*g_m(\cdot,t_k))$ has the same distribution as $(X*g_m(\cdot,t_1+s),\ldots,X*g_m(\cdot,t_k+s))$, which likewise converges in distribution to $(X*g(\cdot,t_1+s),\ldots,X*g(\cdot,t_k+s))$. Since convergence in distribution has unique limits, it thus have follows that $(X*g(\cdot,t_1),\ldots,X*g(\cdot,t_k))$ has the same distribution as $(X*g(\cdot,t_1+s),\ldots,X*g(\cdot,t_k+s))$ and hence that $X*g$ is strictly stationary.

Next, fix $m\in\N$ and $t^*\in \R^d$, and let $R>0$ be arbitrary. We will approximate $X*g_m$ using its Riemann sums. Let $M>0$ be a sufficiently large integer such that $\supp\left(g_m(t-\cdot)\right)\subseteq Q_M(0)$ for all $t\in Q_R(t^*)$. For $n>0$ an integer, partition $Q_M(0)$ into $2^{nd}$ cubes $\left\{Q_{M/2^{n}}(u_i):i\in \{1,\ldots,2^{nd}\}\right\}$ of side length $\frac{M}{2^{n-1}}$. Define the Riemann sum $\mathcal{R}_n:\Omega\times Q_R(t^*)\to \C$ by
\begin{equation}\label{RS}
    \mathcal{R}_n(\omega,t)\coloneq \sum_{i=1}^{2^{nd}}X(\omega,u_i)g_m(t-u_i)\left(\frac{M}{2^{n-1}}\right)^d.
\end{equation}

We claim for each $t\in Q_R(t^*)$ that $\mathcal{R}_n(\cdot,t)$ converges to $X*g_m(\cdot,t)$ in $L^1(\Omega)$ as $n\to\infty$. Let $\varepsilon>0$. Since $g_m(t-\cdot)$ is $0$ outside of $Q_M(0)$, we have that
\begin{equation*}
    X*g(\omega,t)-\mathcal{R}_n(\omega,t)=\sum_{i=1}^{2^{nd}}\int\limits_{Q_{M/2^n}(u_i)}\big(X(\omega,u)g_m(t-u)-X(\omega,u_i)g_m(t-u_i)\big)\text{d}u,
\end{equation*}
where we use the fact that the Lebesgue measure of $Q_{M/2^n}(u_i)$ is $\left(\frac{M}{2^{n-1}}\right)^d$. By the triangle inequality, 
\begin{align*}
    &\E\left[|X*g_m(\cdot,t)-\mathcal{R}_n(\cdot,t)|\right]\\\leq& \sum_{i=1}^{2^{nd}}\int\limits_{Q_{M/2^n}(u_i)}\E\left[|X(\cdot,u)g_m(t-u)-X(\cdot,u_i)g_m(t-u_i)|\right]\text{d}u.
\end{align*}

Next, note that
\begin{align*}
    &\E\left[|X(\cdot,u)g_m(t-u)-X(\cdot,u_i)g_m(t-u_i)|\right]\\
    \leq & \hspace{0.1cm}\E\left[|X(\cdot,u)g_m(t-u)-X(\cdot,u_i)g_m(t-u)|\right]\\
    &+\E\left[|X(\cdot,u_i)g_m(t-u)-X(\cdot,u_i)g_m(t-u_i)|\right] \\
    \leq & \hspace{0.1cm}\E\left[|X(\cdot,u)-X(\cdot,u_i)|\right]\|g_m\|_{L^\infty} \\
    &+ \E\left[|X(\cdot,u_i)|\right]|g_m(t-u)-g_m(t-u_i)|.
\end{align*}
By Jensen's inequality, $\E\left[|X(\cdot,u)-X(\cdot,u_i)|\right]\leq \Big(\E\left[|X(\cdot,u)-X(\cdot,u_i)|^2\right]\Big)^{1/2}$. By mean-square continuity, we can choose $N_1>0$ such that if $n\geq N_1$ and $u\in Q_{M/2^n}(u_i)$ then $\E\left[|X(\cdot,u)-X(\cdot,u_i)|^2\right]<\varepsilon^2$. Similarly, since $g_m$ is continuous and compactly supported and hence uniformly continuous, there exists $N_2>0$ such that if $n\geq N_2$ then $\sup\limits_{i=1,\ldots,2^{nd}}\sup\limits_{u\in Q_{M/2^n}(u_i)}|g_m(t-u)-g_m(t-u_i)|<\varepsilon$. Thus, if $n\geq\max\{N_1,N_2\}$, we have
\begin{align*}
    \E\left[|X*g_m(\cdot,t)-\mathcal{R}_n(\cdot,t)|\right]\leq& \sum_{i=1}^{2^{nd}}\int\limits_{Q_{M/2^n}(u_i)}\varepsilon\|g_m\|_{L^\infty}+\E[|X(\cdot,u_i)|]\varepsilon\text{d}u\\ 
    = &2^{nd}\left(\frac{M}{2^{n-1}}\right)^d\left(\varepsilon\|g_m\|_{L^\infty}+\E[|X(\cdot,0)|]\varepsilon\right)\\
    = &(2M)^d\left(\|g_m\|_{L^\infty}+\E[|X(\cdot,0)|]\right)\varepsilon,
\end{align*}
by strict stationarity. Since $\varepsilon>0$ was arbitrary, we see for each $t\in Q_R(t^*)$ that $\mathcal{R}_n(\cdot,t)$ converges in $L^1(\Omega)$ to $X*g_m(\cdot,t)$ as $n\to\infty$.

Now, fix $t_1,\ldots,t_k,s\in \R^d$. Choose $M>0$ sufficiently large such that $\supp (g_m(t_j-\cdot))\subseteq Q_M(0)$ for all $j$, and define $\mathcal{R}_n(\omega,t)$ as in Equation \ref{RS} (where, in the language above, we take $t^*=t_1$ and $R=2*\max\limits\{|t_1-t_i|:i=2,\ldots,k\}$). We can also partition $Q_M(s)$ into $2^{nd}$ cubes $\left\{Q_{M/2^n}(u_i+s):i\in\{1,\ldots,2^{nd}\}\right\}$, and define the related Riemann sum $\mathcal{R}_{n,s}:\Omega\times Q_R(t^*)\to\C$ by
\[
\mathcal{R}_{n,s}(\omega,t)=\sum_{i=1}^{2^{nd}}X(\omega,u_i+s)g_m((t+s)-(u_i+s))\left(\frac{M}{2^{n-1}}\right)^d.
\]
By the same argument as above, $\mathcal{R}_{n,s}(\cdot,t)$ converges in $L^1(\Omega)$ to $X*g_m(\cdot,t+s)$ as $n\to\infty$ for all $t\in Q_R(t^*)$, and in particular for $t=t_1,\ldots,t_k$. 

Define the $2^{nd}\times k$ matrix $\Psi=(\Psi_{i,j})_{i,j}$ by $\Psi_{i,j}=g(t_j-u_i)\left(\frac{M}{2^{n-1}}\right)^d$. Then, notice that the vectors $(\mathcal{R}_n(\cdot,t_j))_{j}$, $(\mathcal{R}_{n,s}(\cdot,t_j))_j$ are just $\Psi$ applied to the vectors $(X(\cdot,u_i))_{i}$,  $(X(\cdot,u_i+s))_{i}$, respectively. But, the latter two vectors have the same distribution by strict stationarity, and since linear maps are measurable this implies that $(\mathcal{R}_n(\cdot,t_j))_{j}$, $(\mathcal{R}_{n,s}(\cdot,t_j))_j$ have the same distribution. Sending $n\to\infty$ and using the fact that convergence in $L^1(\Omega)$ implies convergence in distribution, we thus have that $(X*g_m(t_j))_{j}$ and $(X*g_m(t_j+s))_j$ have the same distribution. That is, $X*g_m$ is strictly stationary, and so $X*g$ is strictly stationary. This proves part (1)

Following a similar argument, it can also be shown that $X$ and $X*g$ are jointly strictly stationary, thus proving part $(2)$.

It remains to prove part $(3)$. So, suppose that $g$ is continuous and that there exist constants $C,\alpha>0$ such that $|g(t)|\leq \frac{C}{|t|^{d+\alpha}+1}$ for all $t\in \R^d$. Define $h:\R^d\to \C$ by $h(t)\coloneq\sup\limits_{|r|\leq 1}|g(t-r)|$. Clearly, for any $|r|\leq1$, we have that $|g(t-r)|\leq h(t)$. In particular, $|g(t)|\leq h(t)$. Next, notice that $h$ is uniformly bounded by $C$. Moreover, if $|t|>1$, then for all $|r|\leq 1$ we have $|t-r|\geq |t|-|r|\geq |t|-1$. Thus, for $|r|\leq 1$, we see that
\[
|g(t-r)|\leq \frac{C}{|t-r|^{d+\alpha}+1}\leq \frac{C}{(|t|-1)^{d+\alpha}+1}.
\]
In particular, this means that $|h(t)|\leq \frac{C}{(|t|-1)^{d+\alpha}+1}$ for all $|t|> 1$. Since the right hand side is clearly integrable and square-integrable on $\R^d\setminus B_1(0)$, we see that $h\in L^1(\R^d)\cap L^2(\R^d)$. 

As a consequence of Proposition \ref{weak_stat_conv} part $(1)$ and the Fubini-Tonelli Theorem, for each $t\in \R^d$, $X*g(\omega,t)$ exists $P$-a.s. By the same reasoning, we also get that for each $t\in R^d$, $X*h(\omega,t)$ exists $P$-a.s. Let $T\subseteq \R^d$ be a dense, countable subset. By $\sigma$-additivity, there thus exists a set $F\subseteq \Omega$ such that $P(F)=1$ and $X*g(\omega,t),X*h(\omega,t)$ exist for all $\omega\in F, t\in T$.

Now, let $t'\in \R^d$ be arbitrary. By density, there exists a sequence $\{t_j\}_{j=1}^\infty\subseteq T$ such that $|t_j-t'|\leq \frac{1}{2}$ for all $j$ and $|t_j-t'|\to 0$. Fix $\omega \in F$. For all $s\in \R^d$, notice that $X(\omega,s)g(t_j-s)\to X(\omega,s)g(t'-s)$ since $g$ is continuous. 

Next, choose $t''\in T$ such that $|t''-t'|<\frac{1}{2}$. Then, notice that $|(t_j-s)-(t''-s)|= |t_j-t''|\leq |t_j-t'|+|t'-t''|\leq 1$ for all $j,s$.  Thus, we have that $|g(t_j-s)|\leq \sup\limits_{|r|\leq 1} |g((t''-s)-r)| = h(t''-s)$ for all $j$. Since $t''\in T$, we have that $X*h(\omega,t'')$ exists, i.e., $X(\omega,s)h(t''-s)$ is integrable in $s$. Since $|X(\omega,s)g(t_j-s)|\leq |X(\omega,s) h(t''-s)|$,  by the Lebesgue dominated convergence theorem we get that $X(\omega,s)g(t'-s)$ is integrable in $s$, i.e., $X*g(\omega,t')$ exists. Moreover, we get that $X*g(\omega,t_j)\to X*g(\omega,t')$, and so it is easily seen that $X*g(\omega,\cdot)$ is continuous at $t'$ for each $\omega\in F$. 

Since $t'$ was arbitrary, we see that $X*g(\omega,t)$ exists for all $\omega \in F$ and all $t\in \R^d$, and is a continuous function in $t$ for fixed $\omega$. That is, $X*g$ $P$-a.s. has continuous realizations, proving part (3). This proves Proposition \ref{stat_conv}.

\textbf{Proof of Proposition \ref{tau_stationary_countable}.} We assume that $\tau(t)$ has countably many values, i.e., there exists a countable set $\mathcal{A}=\{a_m:m\in\N\}\subseteq \R^d$ such that $P(\tau(\cdot,t)\in \mathcal{A}) = 1$ for all $t\in\R^d$. 

Fix $t_1,\ldots,t_n\in\R^d$ and $A_1,\ldots,A_n\in\mathcal{B}(\C)$. Then, we have that:
\begin{align*}
    &P\left(X_\tau(\cdot,t_i)\in A_i, i=1,\ldots,n\right)\\
    =&\sum_{m_1,\ldots,m_n=0}^\infty P\big(X(\cdot,t_i-a_{m_i})\in A_i\text{ and }\tau(\cdot,t_i)=a_{m_i},i=1,\ldots,n\big).
\end{align*}
Using independence and strict stationarity of $X$ and $\tau$, we see that this is equal to
\begin{align*}
    &\sum_{m_1,\ldots,m_n=0}^\infty P\big(X(\cdot,t_i-a_{m_i})\in A_i,i=1,\ldots,n\big)P\big(\tau(\cdot,t_i)=a_{m_i},i=1,\ldots,n\big)
    \\=&\sum_{m_1,\ldots,m_n=0}^\infty P\big(X(\cdot,t_i+t-a_{m_i})\in A_i,i=1,\ldots,n\big)P\big(\tau(\cdot,t_i+t)=a_{m_i},i=1,\ldots,n\big)
    \\
    =& \sum_{m_1,\ldots,m_n=0}^\infty P\big(X(\cdot,t_i+t-a_{m_i})\in A_i,\tau(\cdot,t_i+t)=a_{m_i},i=1,\ldots,n\big)\\
    = &P(X_\tau(\cdot,t_i+t)\in A_i,i=1\ldots,n).
\end{align*}
Hence, $X_\tau$ is strictly stationary, proving part (1). The proof of part (5) follows by a similar argument. 

For part (2), we perform a similar calculation:
\begin{align*}
    \E\left[|X_\tau(\cdot,t)|\right]=&\sum_{m=0}^\infty\E\left[ |X(\cdot,t-a_m)\mathbbm{1}_{\tau=a_m}|\right]\\
    =&\sum_{m=0}^\infty\E\left[|X(\cdot,t-a_m)|\right]P(\tau=a_m)\\
    =& \hspace{0.1cm}\E\left[|X(\cdot,t)\right],
\end{align*}
by strict stationarity of $X$. Using the fact that $X$ is mean square continuous, one can prove parts (3) and (4) by a similar argument.

\textbf{Proof of Proposition \ref{tau_stationary_continuous}.} Assume that $P$-a.s. the realizations of $X$ are continuous. Let $\mathcal{D}_{n,1}=\frac{1}{2^n}\Z^d$ be the $n$-th dyadic integer lattice, and define
\[
\tau_n(\omega,t)\coloneq\sum_{k\in\mathcal{ D}_{n,1}}k\mathbbm{1}_{B_{k,1}}(\tau(\omega,t)).
\]
Clearly, for each $t\in\R^d$, these simple random variables converge to $\tau(\omega,t)$ $P$-a.s. Hence, $X_{\tau_n}\to X_\tau$ $P$-a.s. for each $t\in\R^d$ because $X$ has continuous sample paths. Since $X_{\tau_n}$ is strictly stationary by the proof Proposition \ref{tau_stationary_countable} part $(1)$ for all $n$ (noting that above we did not use the fact that $\tau$ has $C^1(\R^d)$ realizations and hence the proof still holds), we can argue similarly to how we did in the proof of Proposition \ref{stat_conv} part (1), that $X_\tau$ must be strictly stationary. We prove that $X$ and $X_\tau$ are jointly strictly stationary in a similar way.

It remains to prove parts (2)-(4). For $M>0$, define $f_M:\C\to\C$ by
\begin{equation*}
    f_M(z) = 
    \begin{cases}
        z, & |z|\leq M,\\
        M\frac{z}{|z|}, & |z|>M,
    \end{cases}
\end{equation*}
which is Lebesgue measurable. As in the proof of Proposition \ref{stat_conv}, $f_M(X)$ converges pointwise to $X$ for all $\omega\in\Omega,t\in\R^d,$ as $M\to\infty$. Thus, $f_M(X)_\tau(\omega,t)=f_M(X)(\omega,t-\tau(\omega,t))\to X(\omega,t-\tau(\omega,t))$ as $M\to\infty$. By the Monotone Convergence Theorem \cite{Benedetto_Czaja}, since $|f_M(X)_\tau|\leq |f_N(X)_\tau|$ for $M\leq N$, we have that, for each $t\in\R^d$
\[
\lim\limits_{M\to\infty} \E\left[|f_M(X)_\tau(\cdot,t)|\right]= \E\left[|X_\tau(\cdot,t)|\right].
\] 

Given that $|f_M(X)|\leq M$ everywhere, we see that $|f_M(X)_{\tau_n}|\leq M$ everywhere. Also, since $f_M$ is continuous, $f_M(X)$ $P$-a.s. has continuous sample paths, and so $f_M(X)_{\tau_n}\to f_M(X)_{\tau}$ $P$-a.s. for each $t\in \R^d$. Thus, by the Lebesgue dominated convergence theorem \cite{Benedetto_Czaja}, we have that 
\[
\lim\limits_{n\to\infty}\E\left[|f_M(X)_{\tau_n}(\cdot,t)|\right] = \E\left[|f_M(X)_\tau(\cdot,t)|\right] \text{ for all }t\in\R^d
\]
But, from Proposition \ref{tau_stationary_countable} part (2), $\E\left[|f_M(X)_{\tau_n}(\cdot,t)|\right] = \E\left[|f_M(X)(\cdot,t)|\right]$ for all $t\in\R^d$ and for all $n$. So, $\E\left[|f_M(X)_\tau(\cdot,t)|\right] = \E\left[|f_M(X)(\cdot,t)|\right]$ for all $t\in\R^d$. Applying the limits above, we thus see that
\[
\E\left[|X_\tau(\cdot,t)|\right] = \lim\limits_{M\to\infty}\E\left[|f_M(X)_\tau(\cdot,t)|\right] =\lim\limits_{M\to\infty} \E\left[|f_M(X)(\cdot,t)|\right] = \E\left[|X(\cdot,t)|\right].
\]
Parts (3) and (4) are similarly proven. \QEDB

\section*{Declarations}
\newline

\textbf{Use of Artificial Intelligence}: Anthropic’s Claude was used at the end of preparation of this work to check for grammar and spelling errors as well as for identification of additional potentially relevant literature. It should be noted that this paper had been largely finished well before these models became widely useful. The authors assume responsibility for all content.

\bibliographystyle{siamplain}
\bibliography{references}
\end{document}